%% file: main.tex
\pdfoutput=1
\documentclass[letterpaper]{article} % DO NOT CHANGE THIS
\usepackage[preprint]{aaai2027}  % DO NOT CHANGE THIS
\usepackage[hyphens]{url}  % DO NOT CHANGE THIS
\usepackage{graphicx} % DO NOT CHANGE THIS
\usepackage{natbib}  % DO NOT CHANGE THIS AND DO NOT ADD ANY OPTIONS TO IT
\usepackage{caption} % DO NOT CHANGE THIS AND DO NOT ADD ANY OPTIONS TO IT
\usepackage{algorithm}
\usepackage{algorithmic}
\usepackage[caption=false,font=footnotesize,labelfont=rm,textfont=rm]{subfig}

\usepackage{booktabs}

\usepackage{amsmath,amssymb}
\newcommand{\vphi}{\boldsymbol{\phi}}
\DeclareMathOperator*{\argmin}{arg\,min}
\renewcommand{\dblfloatpagefraction}{.9}

\title{Similarity Is Not Recurrence: \\Occupancy Routing for Continual Offline Navigation}
\author{
        Chaofan Pan\textsuperscript{\rm 1},
    Jiafen Liu\textsuperscript{\rm 1},
    Xiangyu Jiang\textsuperscript{\rm 1},
    Zhiyong Li\textsuperscript{\rm 1},
    Wei Wei\textsuperscript{\rm 2},
    Xin Yang\textsuperscript{\rm 1}\corresponding
}
\affiliations{
    \textsuperscript{\rm 1}Southwestern University of Finance and Economics \qquad
    \textsuperscript{\rm 2}Shanxi University\\
    pan.chaofan@foxmail.com,
    jfliu@swufe.edu.cn,
    jxylingyue@163.com,
    liz@swufe.edu.cn,\\
    weiwei@sxu.edu.cn,
    yangxin@swufe.edu.cn
}

\begin{document}

\maketitle

\begin{abstract}
\input{sections/0_abstract.tex}
\end{abstract}

\begin{links}
    \link{Code}{https://github.com/ChaofanSWUFE/OccRoute}
\end{links}

\input{sections/1_introduction.tex}
\input{sections/2_related_work.tex}
\input{sections/3_setup_diagnosis.tex}
\input{sections/4_method.tex}
\input{sections/5_experiments.tex}
\input{sections/6_analysis.tex}
\input{sections/7_conclusion.tex}

\section*{Acknowledgments}
This work was supported by the National Natural Science Foundation of China (Nos. 62476228).

\bibliography{references}

% ---- Full Technical Appendix (bundled in arXiv extended version) ----
\clearpage
\appendix
\setcounter{figure}{0}
\setcounter{table}{0}
\renewcommand{\thefigure}{A\arabic{figure}}
\renewcommand{\thetable}{A\arabic{table}}
\renewcommand{\topfraction}{0.9}
\renewcommand{\bottomfraction}{0.8}
\renewcommand{\textfraction}{0.1}
\renewcommand{\floatpagefraction}{0.85}
\renewcommand{\dbltopfraction}{0.9}
\renewcommand{\dblfloatpagefraction}{0.85}
\setcounter{topnumber}{3}
\setcounter{bottomnumber}{2}
\setcounter{totalnumber}{4}
\setcounter{dbltopnumber}{3}
\makeatletter
\setlength{\@fptop}{0pt}
\setlength{\@fpsep}{8pt plus 2pt}
\setlength{\@fpbot}{0pt plus 1fil}
\setlength{\@dblfptop}{0pt}
\setlength{\@dblfpsep}{8pt plus 2pt}
\setlength{\@dblfpbot}{0pt plus 1fil}
\makeatother
\input{sections/A_appendix.tex}

\end{document}

%% file: sections/0_abstract.tex
Continual offline reinforcement learning needs to address whether an incoming dataset should reuse protected policy capacity or receive a new allocation, without online interaction or trajectory replay. Behavioral affinity can guide this decision, but a shared similarity scale often conflates transferable behavior with task recurrence. In this paper, we introduce self-normalized Occupancy Routing (\textbf{OccRoute}), a parameter-free boundary rule that compares where demonstrations travel against their task-internal coverage variation. The router keeps only compact spatial statistics and retains no trajectories, yet it recovers exact maze partitions across three standard full-batch navigation streams while allocating fewer policy copies than per-task expansion and outperforming adapted behavioral affinity criteria on partition recovery. Allocation and matched-copy controls separate the protection provided by copy diversity from the gain of recurrence-aware routing on occurrence-disjoint data, while a 25-task stream separates policy-copy scaling from per-occurrence mask growth in the protected backend. Together, these results establish occupancy routing as a lightweight recurrence statistic and clarify the coverage and backend conditions required for reliable long-horizon reuse.

%% file: sections/1_introduction.tex
\section{Introduction}

An agent that learns from a sequence of offline datasets faces a core systems question at every task boundary: should it reuse existing policy capacity, or allocate fresh capacity for a new task? Continual reinforcement learning formalizes this non-stationary setting, where sharing parameters across tasks risks catastrophic forgetting \citep{abel2024definition, khetarpal2022towards, pan2026survey}. Offline learning sharpens the problem further: each task arrives as a fixed demonstration batch without online interaction or a replay buffer, so the routing decision must rely entirely on statistics computed from the incoming dataset \citep{levine2020offline, gai2023oer}.

A natural strategy is routing by behavioral affinity: tasks that share similar action distributions or latent transition statistics reuse the same protected module \citep{zurek2026tsn, huang2024mhdt, hu2024compoformer}. Navigation exposes a fundamental ambiguity in this principle. Distinct mazes can be solved using nearly identical turns and forward motions, compressing action and raw-observation descriptors into a narrow distance range. Under a shared absolute threshold, behavioral affinity may treat a novel maze as familiar and route multiple environments into one copy, progressively overwriting it. Per-signal calibration can recover maze identity from behavioral statistics, but it sacrifices a single operating rule that remains label-free at deployment across signals and streams.

Allocating a fresh copy at every task boundary prevents destructive interference, yet it expands linearly with occurrences and never recognizes returning environments. Prior analyses of continual reinforcement learning similarly distinguish preventing overwrite from achieving structured reuse \citep{wolczyk2022disentangling, kessler2022same}. Separating these mechanisms requires answering two questions: how much retention comes from diverse protected allocation alone, and when does a boundary descriptor enable recurrence-aware reuse under realistic demonstration coverage?

\begin{figure*}[t]
    \centering
    \subfloat[Signal]{\includegraphics[width=0.33\textwidth]{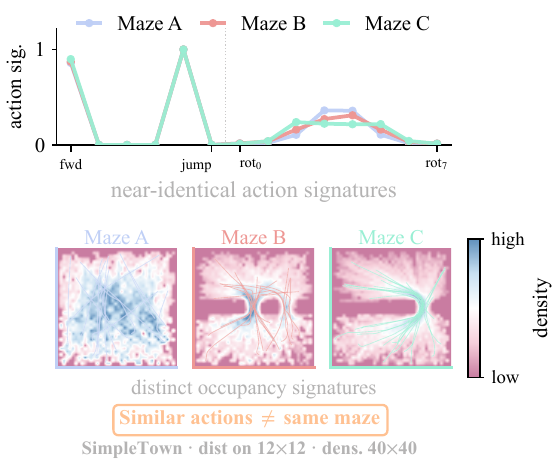}}
    \subfloat[Mechanism]{\includegraphics[width=0.33\textwidth]{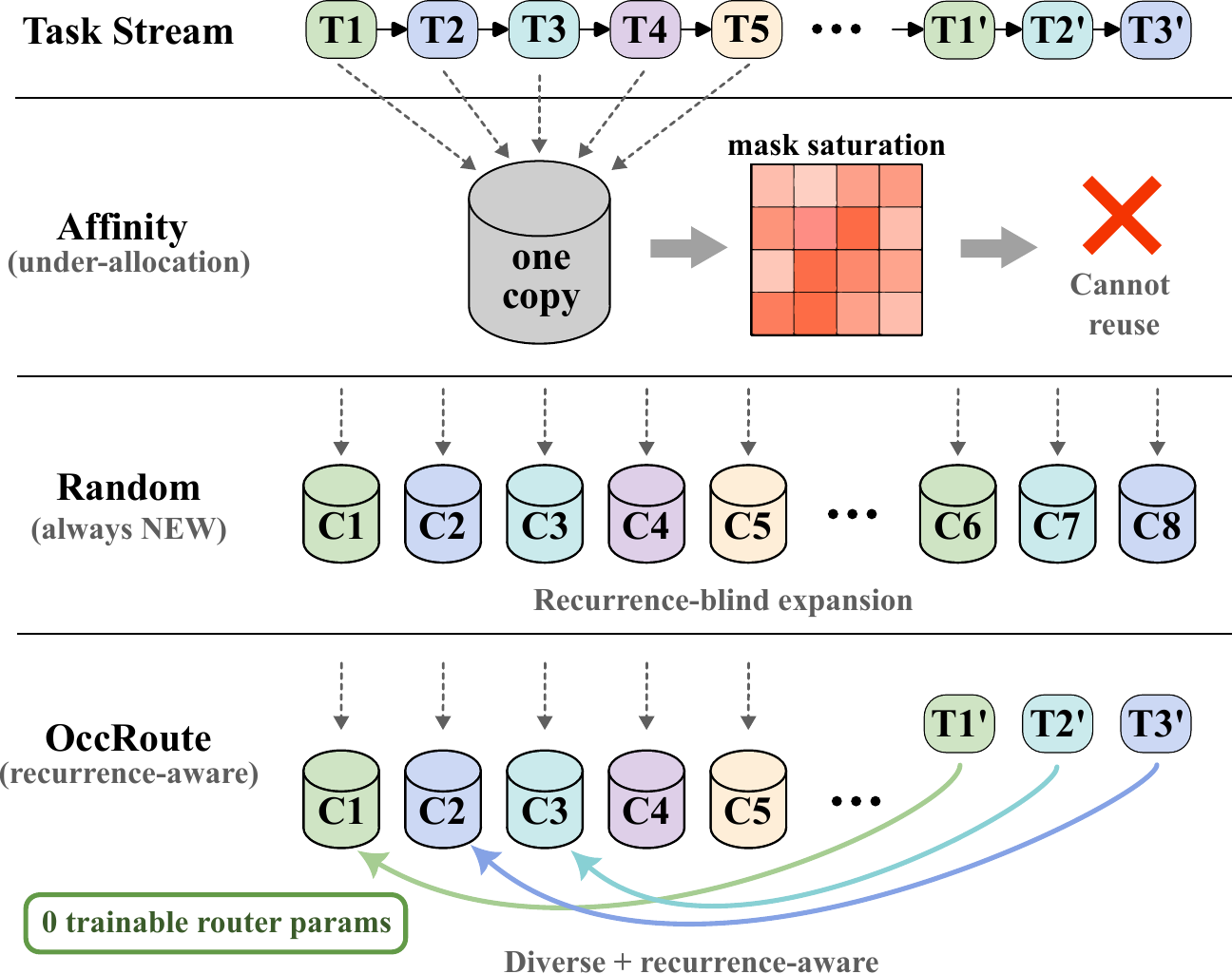}}
    \subfloat[Payoff]{\includegraphics[width=0.33\textwidth]{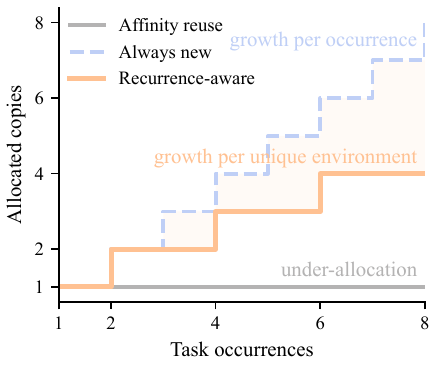}}
    \caption{\textbf{Behavioral affinity is not recurrence.} (a)~Action marginal overlap versus occupancy separation across SimpleTown mazes. (b)~Under-allocation, recurrence-blind expansion, and recurrence-aware routing. (c)~Policy-copy growth under each allocation rule.}
    \label{fig:hero}
\end{figure*}

In this paper, we propose self-normalized Occupancy Routing (OccRoute), which routes by \emph{where} demonstrations travel rather than \emph{how} the agent moves. Given known task boundaries, position observations in a shared coordinate frame, and access to each task batch before training, OccRoute summarizes each task by a normalized spatial occupancy histogram and estimates within-task coverage variation via repeated subsampling.
As shown in Figure~\ref{fig:hero}, dividing cross-task distance by the combined task-internal scales yields a dimensionless reuse rule with approximately one KiB per prototype, zero trainable router parameters, and no retained trajectories. Across standard, occurrence-disjoint, matched-copy, and 25-task evaluations, we characterize both occupancy routing gains and the coverage, coordinate, and backend-mask conditions governing long-horizon reuse.

In summary, this paper makes three contributions:
\begin{itemize}
\item We separate allocation diversity from recurrence recognition in continual offline navigation, showing why behavioral affinity can under-allocate under shared operating points and why raw success alone conflates protection with reuse.
\item We introduce OccRoute, a parameter-free boundary rule that normalizes spatial occupancy distance by task-internal subsampling variation, using KiB-scale routing state and retaining no demonstrations.
\item We evaluate standard streams, occurrence-disjoint and matched-copy controls, and a balanced 25-task stream to isolate recurrence-aware routing gains, coverage sensitivity, and per-occurrence mask scaling.
\end{itemize}

%% file: sections/2_related_work.tex
\section{Related Work}

\paragraph{Continual offline RL and replay.}
Continual reinforcement learning studies sequential adaptation while retaining prior competence \citep{abel2024definition, khetarpal2022towards, caccia2023task}. In the offline regime, each task is learned from a fixed dataset without environment interaction \citep{levine2020offline}. Experience replay and generative rehearsal remain strong baselines \citep{rolnick2019experience, gai2023oer, isele2018selective, liu2024cugro, hu2024cod}, but their memory scales with stored or synthesized trajectories. We operate in the stricter replay-free setting that spends memory only on policy parameters, task masks, and lightweight routing metadata, treating replay methods as reference points.

\paragraph{Similarity-based reuse and structural growth.}
Within modular continual learning, several methods combine similarity assessment with protected parameter reuse. TSN-Affinity \citep{zurek2026tsn} routes offline RL tasks across masked copies using source-subnetwork action prediction loss or encoder latent KL divergence, while sequence and compositional learners add task heads, adapters, or policy mixtures \citep{huang2024mhdt, chen2021decision, hu2024compoformer}. In supervised continual learning, SDR \citep{wang2022sdr} reuses feature extractors via variational distribution similarity and label association, and CAT \citep{ke2020cat} pairs task-similarity estimation with masking and selective knowledge transfer. An orthogonal family allocates capacity unconditionally at every boundary, including Progressive Neural Networks (PNN) \citep{rusu2016progressive}, independent per-task training without reuse (Scratch-$N$) \citep{kobanda2025benchmark}, consolidation schedules \citep{schwarz2018progress, kaplanis2019policy}, policy subspaces such as HiSPO \citep{gaya2022building, kobanda2024hispo}, and supermask or modular architectures \citep{mallya2018packnet, wortsman2020supermasks, beniwhiwhu2023lifelong, nath2023sharing, mendez2022modular}. OccRoute builds directly on protected-mask isolation from TSN-Affinity and replaces affinity routing with a parameter-free spatial occupancy descriptor normalized by task-internal subsampling variation, avoiding learned encoders, generative models, or retained routing samples.

\paragraph{Statistical context detection and occupancy descriptors.}
Deciding whether an incoming task is new or recurring also has strong statistical precedents. SWOKS \citep{dick2025StatisticalContext} applies Kolmogorov-Smirnov tests over sliced-Wasserstein distances to reuse or allocate policy masks in lifelong RL. Probabilistic expansion methods such as MOLe \citep{nagabandi2018deep}, LLIRL \citep{wang2022llirl}, and CN-DPM \citep{lee2020cndpm} use Chinese restaurant or Dirichlet process mixture priors to retrieve or spawn models online without known task boundaries. Task-free continual learning and online meta-learning similarly infer switches or latent context from interaction \citep{aljundi2019taskfree, sow2024algorithm, rakelly2019efficient, zintgraf2020varibad}. In contrast, our offline setting provides known dataset boundaries while hiding recurrence identity and forbidding online rollouts. Whereas state occupancy and successor representations have primarily served value transfer \citep{chua2024successor, garces2025adaptive}, OccRoute uses occupancy as a compact batch descriptor connected to two-sample comparison \citep{gretton2012kernel}. Complementary analyses of interference and plasticity \citep{kessler2022same, wolczyk2022disentangling, abbas2023loss, dohare2024loss} motivate separating destructive overwrite protection from genuine recurrence recognition.

%% file: sections/3_setup_diagnosis.tex
\section{Problem Setup and Routing Diagnosis}

\subsection{Setting and Notation}

We study task-incremental continual offline reinforcement learning for 3D maze navigation. The agent receives a sequence of tasks $T_1,\ldots,T_N$, each provided as a fixed dataset $D_t$ of demonstration episodes on a single maze. Task boundaries are known, whereas maze identity is hidden. A stream may revisit earlier mazes across task indices, and the router must infer recurrence from demonstrations alone. The partition grouping task indices by hidden maze identity is the \emph{oracle recurrence partition}; for OccRoute, it is used only for scoring. Each frame includes agent position in a shared coordinate frame, which OccRoute uses solely to construct occupancy signatures. The three standard navigation streams follow eight-task sequences in the public Continual NavBench codebase\footnote{\raggedright\url{https://github.com/anosubcog9438/continual-nav-bench} (commit 5930ba5)} \citep{kobanda2025benchmark}, which extend the four-task sequences summarized in the appendix of the Continual NavBench paper (see Table~\ref{tab:stream_definitions} and Appendix~A.2).

All methods share a Hierarchical goal-conditioned Behavior-Cloning (HBC) backbone whose high-level network predicts waypoints and whose low-level network outputs motor commands. Protected multi-copy methods assign each task occurrence to an existing or newly created policy copy with task-specific high-level masks. Control performance is measured by final-average success after task $N$ and forgetting, the mean drop from the peak success of each task \citep{diazrodriguez2018metrics}. Routing quality is scored against the oracle partition via pairwise F1, Adjusted Rand Index (ARI), Normalized Mutual Information (NMI), exact partition recovery, false merges, and false splits. Retained payload sums policy tensors, per-task and consolidated masks, router state, and any stored samples.

\subsection{Behavioral Affinity Versus Occupancy Routing}

A boundary router maps each dataset $D_t$ to a signature $\vphi_t$ and compares it with stored prototypes. An absolute-threshold rule reuses a prototype when $\min_i d(\vphi_t,\vphi_i)<\tau$, assuming a single distance threshold remains valid across tasks and signals. To diagnose why this assumption fails for behavioral descriptors, we evaluate two families of non-occupancy comparators alongside occupancy: lightweight moment signatures (channel-wise action moments with sine/cosine rotation, and raw-observation moments, detailed in Appendix~A.1) for fixed-threshold and offline diagnostics, and HBC-adapted source-policy action-loss and encoder-latent KL criteria following \citet{zurek2026tsn} for end-to-end standard-stream evaluation.

\subsection{Diagnostic Evidence}

\begin{figure}[t]
    \centering
    \includegraphics[width=0.75\columnwidth]{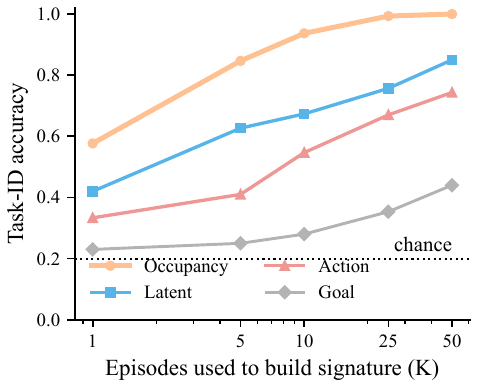}
\caption{Transductive maze identification from occupancy, raw-observation (latent), action, and goal-coordinate signatures (seed $0$, episode-disjoint pools, global preprocessing, 1-NN, $60$ query batches per maze and $K$, chance $0.20$).}
    \label{fig:signal_separability}
\end{figure}

\begin{figure}[t]
    \centering
    \includegraphics[width=0.99\columnwidth]{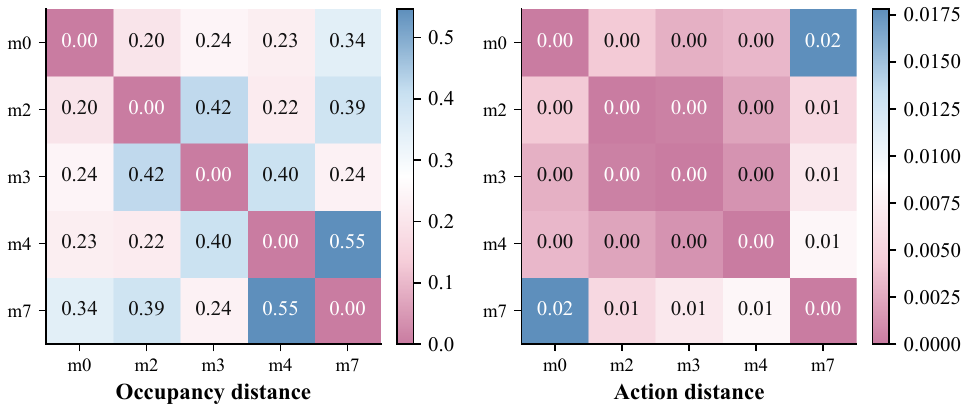}
    \caption{Pairwise cross-maze cosine distances among five SimpleTown mazes under occupancy (left) and action-moment (right) signatures.}
    \label{fig:signal_distance}
\end{figure}

We first test whether boundary descriptors distinguish mazes from episode-disjoint batches. In Figure~\ref{fig:signal_separability}, occupancy approaches perfect one-nearest-neighbor identification once a few tens of episodes are pooled, whereas action and raw-observation statistics remain substantially lower across the measured episode range. Figure~\ref{fig:signal_distance} reveals the geometric cause: cross-maze occupancy distances span a wide range, while cross-maze action distances collapse near zero because distinct mazes share local movement primitives.

Behavioral descriptors still carry maze information, as confirmed by held-out task-batch rankings in Appendix~A.5. The bottleneck is operating-point transfer: compressed distance scales make a shared absolute threshold prone to under-allocation and mask saturation. Our experiments therefore evaluate both HBC-adapted published affinity criteria and signal-calibrated controls alongside occurrence-disjoint comparisons.

%% file: sections/4_method.tex
\section{OccRoute}

OccRoute routes incoming task batches using \emph{where} demonstrations travel and normalizes cross-task distance by within-task coverage variation (Figure~\ref{fig:hero}). It modifies only the boundary assignment, leaving the hierarchical behavior-cloning objective and protected-mask updates unchanged.

\paragraph{Copies, prototypes, and lifecycle.}
A \emph{copy} is an independently selectable pair of high-level and low-level policy parameter sets. Each allocated copy $i \in \{1,\ldots,M\}$ is indexed by a fixed \emph{prototype} $(\vphi_i, r_i)$, consisting of the occupancy center and task-internal radius computed from the first task occurrence that created copy $i$. When a later occurrence $t$ routes to an existing copy $i^\star$, OccRoute keeps prototype $(\vphi_{i^\star}, r_{i^\star})$ unchanged, creates and trains a new high-level task mask for occurrence $t$ inside copy $i^\star$, and records the mapping from occurrence $t$ to copy $i^\star$ for evaluation. If no stored prototype matches, OccRoute allocates copy $M+1$, stores $(\vphi_t, r_t)$ as prototype $M+1$, and initializes its first mask.

\paragraph{Occupancy signature.}
For each stream, OccRoute initializes a $G\times G$ grid ($G=12$) from the two highest-variance position axes of the first task and keeps the grid bounds fixed thereafter, clipping out-of-range coordinates to boundary cells. For task $T_t$, each episode yields a normalized $G\times G$ visited-cell histogram, and averaging across episodes gives the task center $\vphi_t$ with equal episode weight (approximately $1.1$~KiB in double precision). Cross-task distances use cosine distance $d_{\cos}(\mathbf{a},\mathbf{b})=1-\mathbf{a}\cdot\mathbf{b}/(\|\mathbf{a}\|\,\|\mathbf{b}\|)$, comparing spatial distribution shape rather than total trajectory length.

\paragraph{Task-internal radius and routing rule.}
Because different batches from the same maze vary in trajectory coverage, OccRoute estimates an empirical within-task scale by drawing $B=32$ deterministically seeded half-episode subsets without replacement. Letting $\vphi_t^{(b)}$ denote the center of subset $b$, the \emph{repeated-subsampling radius} $r_t$ is the $0.95$ linear-interpolated quantile of $d_{\cos}(\vphi_t^{(b)},\vphi_t)$. The full seed construction appears in Appendix~A.1.

At task boundary $t$, for every stored prototype $i \in \{1,\ldots,M\}$, OccRoute computes the dimensionless score
\begin{equation}
z_{t,i}=\frac{d_{\cos}(\vphi_t,\vphi_i)}
{\max(r_t+r_i,\epsilon)},\qquad \epsilon=10^{-12},
\label{eq:normalized_route_score}
\end{equation}
and selects $i^\star=\argmin_{i\in\{1,\ldots,M\}} z_{t,i}$. It reuses copy $i^\star$ when $z_{t,i^\star}\leq\gamma$ and allocates a new copy otherwise (Algorithm~\ref{alg:occroute}). Dividing by $r_t+r_i$ symmetrically accounts for coverage variation in both the incoming batch and stored prototype. Because $r_t$ measures sampling spread of a subset mean, its magnitude depends on batch size and coverage rather than providing a fixed-error confidence region.

\begin{algorithm}[t]
\caption{OccRoute task routing}
\label{alg:occroute}
\begin{algorithmic}[1]
\REQUIRE task data $D_t$, prototypes $\{(\vphi_i,r_i)\}_{i=1}^{M}$, grid $G$,
subsampling count $B$, threshold $\gamma$
\STATE $\vphi_t \leftarrow$ mean episode-normalized occupancy histogram of $D_t$
\STATE $r_t \leftarrow Q_{0.95}(\{d_{\cos}(\vphi_t^{(b)},\vphi_t)\}_{b=1}^{B})$
\IF{$M>0$}
    \STATE $z_{t,i}\leftarrow d_{\cos}(\vphi_t,\vphi_i)/\max(r_t+r_i,\epsilon)$ for every $i \in \{1,\ldots,M\}$
    \STATE $i^\star\leftarrow\argmin_{i\in\{1,\ldots,M\}} z_{t,i}$
\ENDIF
\IF{$M>0$ \textbf{and} $z_{t,i^\star}\leq\gamma$}
    \STATE reuse copy $i^\star$ and keep prototype $(\vphi_{i^\star},r_{i^\star})$ unchanged
\ELSE
    \STATE allocate copy $M+1$ and store prototype $(\vphi_t,r_t)$
\ENDIF
\STATE create, train, and store a high-level mask for task $t$
\STATE train the routed policy copy on $D_t$ under this mask
\end{algorithmic}
\end{algorithm}

\paragraph{Protected updates and memory.}
Following the protected-mask backend of TSN-Affinity \citep{zurek2026tsn}, only the high-level waypoint network applies binary task masks over hidden linear weights (keep ratio $0.25$), protecting previously selected positions and freezing non-maskable high-level parameters after the first task. The low-level motor network is routed to the same copy identity but remains unmasked and trainable within that copy. The router itself adds zero trainable parameters and retains no trajectories, storing only prototypes, stream grid bounds, and task-to-copy mappings. Policy-copy payload therefore scales with routed clusters, whereas total retained state also includes per-occurrence high-level masks (full protocol in Appendix~A.1).

%% file: sections/5_experiments.tex
\section{Experiments}
\label{sec:experiments}

We evaluate four questions: whether occupancy routing recovers recurrence on standard streams, whether it improves occurrence-disjoint performance at matched capacity, how policy-copy scaling separates from backend mask growth over long streams, and how coverage, threshold choice, and runtime constrain deployment (streams in Table~\ref{tab:stream_definitions}, full setup and protocol matrix in Appendix~A.1).

\input{figures/tables/tab_stream_definitions.tex}
\input{figures/tables/tab_main_results.tex}

\subsection{Standard-Stream Utility and Capacity}

OccRoute achieves strong navigation success while recovering exact recurrence partitions across all three standard streams. In Table~\ref{tab:main_results}, OccRoute recovers the five-maze SimpleTown partition and both four-maze AmazeVille partitions in every seed (9/9 overall, routes in Appendix~A.2), staying close to eight-copy PNN while allocating fewer copies than PNN and Scratch-$N$. Unlike Scratch-$N$, which trains and retains an independent policy for every task occurrence without reuse, OccRoute consolidates returning mazes into shared protected copies.

Comparing against behavioral-affinity baselines isolates the routing benefit of occupancy. TSN-Core runs the single-copy protected-mask backbone without affinity routing and suffers severe interference on AmazeVille. When the published source-policy action-loss and encoder-latent KL criteria of TSN-Affinity \citep{zurek2026tsn} are adapted to the same HBC backbone (18 full runs, Appendix~A.2), both become competitive on navigation success yet recover only 3/9 and 2/9 exact partitions respectively while storing 256 routing samples per task. On SimpleTown Topo-1, adapted action affinity preserves high success by allocating eight copies without recognizing any return, reinforcing that raw success and recurrence recognition must be evaluated separately.

\begin{figure}[t]
    \centering
    \includegraphics[width=0.9\columnwidth]{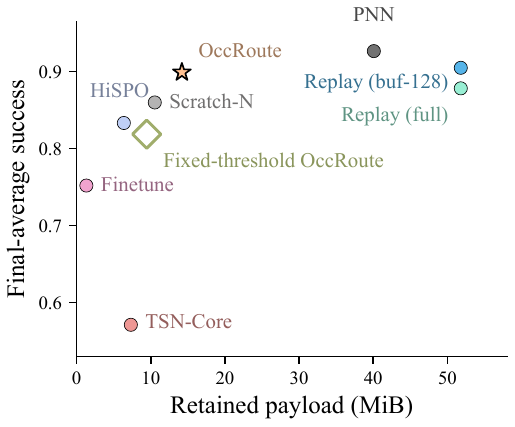}
    \caption{Final-average success versus retained payload on AmazeVille Topo-2. OccRoute recovers the four-copy partition, whereas Fixed-threshold OccRoute merges mazes into two copies.}
    \label{fig:capacity_pareto}
\end{figure}

Figure~\ref{fig:capacity_pareto} illustrates the memory-performance tradeoff on AmazeVille Topo-2. Fixed-threshold OccRoute merges distinct mazes into two copies and loses success, whereas OccRoute recovers all four mazes and approaches PNN and full replay at substantially lower payload (Appendix~A.9 provides the remaining streams and byte breakdowns).

Repeated occurrences in the standard streams use identical full-maze episode sets, so duplicate-set detection or fixed $\tau=0.05$ also recovers all nine partitions (Appendix~A.2). The occurrence-disjoint protocol removes this overlap. Fixed-threshold OccRoute uses flattened transitions rather than episode-normalized histograms, although both aggregations produce identical routes at $\tau=0.15$ across all nine runs (Appendix~A.1).

\subsection{Occurrence-Disjoint Routing and Capacity-Matched Controls}

\input{figures/tables/tab_signal_ablation.tex}

Before testing disjoint data, Table~\ref{tab:signal_ablation} isolates allocation diversity under one shared absolute threshold. Action-moment and latent-moment descriptors collapse into one copy and degrade sharply, whereas recurrence-blind random allocation prevents collapse by spending eight copies. Fixed-threshold occupancy reaches a similar performance band with fewer copies (sensitivity in Appendix~A.8). Appendix~A.3 shows that per-signal labeled calibration with an oracle copy cap allows action and latent moments to recover the same route, demonstrating that the collapse stems from the shared operating point rather than an absence of maze information.

\input{figures/tables/tab_equal_budget_signal.tex}

Table~\ref{tab:equal_budget_signal} evaluates occurrence-disjoint training with $K=25$ episodes per occurrence. On AmazeVille Topo-1 under $\gamma=2$, occupancy preserves stronger recurrence structure than action or latent moments, whereas all three signals under-allocate on SimpleTown Topo-1. Self-normalized occupancy recovers 3/3 exact SimpleTown partitions when the budget increases to $K=83$ (Appendix~A.9). Five-split diagnostics give occupancy the strongest identity ranking on all three streams, reaching AUROC $0.971$ versus $0.817$ and $0.842$ for action and latent moments on AmazeVille Topo-2. Step-matched subsampling further separates coverage from episode independence: uniform 16-step sampling retains AUROC $0.946$, compared with $0.529$ for 16-step prefixes (Appendix~A.5).

The lower block of Table~\ref{tab:equal_budget_signal} compares complete routing rules on AmazeVille Topo-2 using identical episode-weighted histograms and Leave-One-Stream-Out (LOSO) thresholds selected without access to the target stream ($\gamma=1.17$, $\tau=0.086$; calibration details in Appendix~A.9). Under LOSO tuning, OccRoute matches fixed-threshold success with fewer than half as many copies ($0.800$ on $3.0$ copies versus $0.788$ on $6.7$). At identical final copy counts and model bytes per seed, it outperforms capacity-limited HBC action affinity in every seed (mean $+6.4$ percentage points) and improves mean success over matched-copy random allocation by $+5.3$ percentage points (full eight-arm and per-seed results in Appendix~A.9).

These controls also define the operating range. No method recovers an exact AmazeVille Topo-2 partition at $K=25$, while LOSO OccRoute reaches 2/3 exact partitions at $K=33$ (Appendix~A.9). Default fixed-threshold occupancy retains the highest mean success, showing that the self-normalization benefit is specific to capacity-constrained operating points. Forward-transfer comparisons are modest on AmazeVille Topo-1 and near zero on SimpleTown Topo-1 (Appendix~A.2).

\subsection{Long-Stream Scaling}

\begin{figure*}[t]
    \centering
    \subfloat[Retained-state growth: policy copies follow routed clusters, while masks grow per occurrence.\label{fig:longstream_capacity}]{\includegraphics[width=0.42\textwidth]{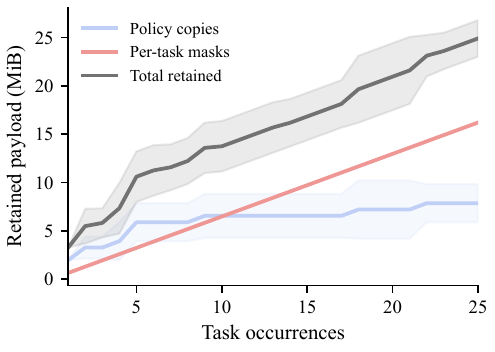}}
    \hfill
    \subfloat[Routing evolution: pairwise F1 ($0$ before first return at task 6) and copy count across seeds.\label{fig:longstream_routing}]{\includegraphics[width=0.42\textwidth]{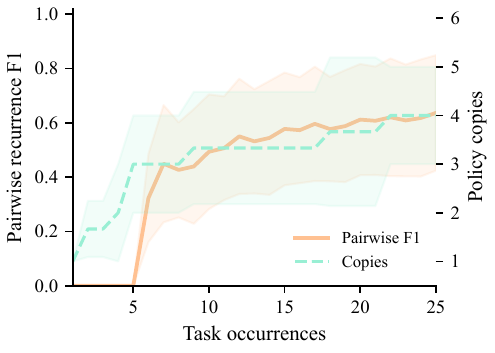}}
    \caption{Balanced 25-task stream (five SimpleTown mazes repeated five times, $K=50$ disjoint episodes per occurrence; three-seed means with sample-SD bands).}
    \label{fig:longstream_scaling}
\end{figure*}

A balanced 25-task stream separates router reuse from backend mask scaling (Figure~\ref{fig:longstream_scaling}). Policy-copy memory changes only when OccRoute allocates a copy, whereas per-occurrence \texttt{float32} masks grow at every boundary from $0.65$~MiB (task 1) to $16.2$~MiB (task 25). Final pairwise F1 is $0.636\pm0.212$ over $4.0\pm1.0$ copies and final success stays $0.868\pm0.117$, though no seed recovers the full five-maze partition (Appendix~A.10). Lossless bit-packing reduces per-task binary mask payload by ${\approx}32\times$ in component measurements (Appendix~A.9) without changing linear $O(N)$ accumulation or the runtime loader. This stream reports copy reuse and mask growth without matched baselines.

\subsection{Sensitivity and Runtime}

The default operating point $\gamma=2$ was selected on the standard streams, whereas the decoupled AmazeVille Topo-2 study uses $\gamma=1.17$ via LOSO without access to the target stream (selection metric and development splits in Appendix~A.9). In one-factor routing sweeps (Appendix~A.11), $\gamma$ exhibits the largest F1 range, followed by episode budget and subset fraction, while grid resolution and subsampling count matter less once occupancy is resolved. Appendix~A.9 also reports how the empirical radius changes with episode budget.

Robustness audits (Appendix~A.11) show exact recovery across 100 task-order permutations on SimpleTown Topo-1 and AmazeVille Topo-1, but order sensitivity on AmazeVille Topo-2 despite low clipping. Support shifts, matched-support distinct mazes, and coordinate transforms induce expected false splits or merges because occupancy tracks the observed spatial distribution rather than coordinate-free topology. Among routing-only alternatives, updating prototypes improves mean F1 without removing exact-partition failures, and kernel MMD with labeled leave-one-stream-out thresholds recovers two of three streams, while label-free permutation calibration remains future work. Because routing runs once per task boundary, boundary overhead is negligible: median $1.268$~ms on one CPU thread versus $0.497$~ms per batch-one policy inference step.

%% file: figures/tables/tab_stream_definitions.tex
% AUTO-GENERATED from stream definitions.
\begin{table}[t]
\centering
\renewcommand{\arraystretch}{1.05}
\setlength{\aboverulesep}{0pt}
\setlength{\belowrulesep}{0pt}
\footnotesize
\setlength{\tabcolsep}{2.5pt}
\caption{Continual NavBench eight-task streams. U counts unique mazes. Recur.\ lists one-based reappearance
indices. The bracketed sequence is the oracle partition used only for scoring.
S/A denote SimpleTown/AmazeVille. H/L is the AmazeVille height mode.}
\label{tab:stream_definitions}
\begin{tabular}{l|cc|p{0.49\columnwidth}}
\toprule
\textbf{Stream} & \textbf{U} & \textbf{Recur.} & \textbf{Maze sequence / oracle route} \tabularnewline
\midrule
ST Topo-1 & 5 & 3,6,8 & \raggedright \mbox{S-0}/\allowbreak \mbox{S-3}/\allowbreak \mbox{S-0}/\allowbreak \mbox{S-2}/\allowbreak \mbox{S-4}/\allowbreak \mbox{S-0}/\allowbreak \mbox{S-7}/\allowbreak \mbox{S-2}; \texttt{[0,1,0,2,3,0,4,2]} \tabularnewline
AV Topo-1 & 4 & 3,4,5,7 & \raggedright \mbox{A-2H}/\allowbreak \mbox{A-4H}/\allowbreak \mbox{A-4H}/\allowbreak \mbox{A-2H}/\allowbreak \mbox{A-4H}/\allowbreak \mbox{A-3H}/\allowbreak \mbox{A-4H}/\allowbreak \mbox{A-1H}; \texttt{[0,1,1,0,1,2,1,3]} \tabularnewline
AV Topo-2 & 4 & 2,5,7,8 & \raggedright \mbox{A-1L}/\allowbreak \mbox{A-1L}/\allowbreak \mbox{A-4L}/\allowbreak \mbox{A-3L}/\allowbreak \mbox{A-1L}/\allowbreak \mbox{A-2L}/\allowbreak \mbox{A-3L}/\allowbreak \mbox{A-2L}; \texttt{[0,0,1,2,0,3,2,3]} \tabularnewline
\bottomrule
\end{tabular}
\end{table}

%% file: figures/tables/tab_main_results.tex
% AUTO-GENERATED by gen_tab_main_results.py.
\begin{table*}[t]
\centering
\renewcommand{\arraystretch}{0.98}
\setlength{\aboverulesep}{0pt}
\setlength{\belowrulesep}{0pt}
\small
\setlength{\tabcolsep}{3.5pt}
\caption{Standard Continual NavBench final-average success (mean$\pm$sample SD,
3 seeds, \textbf{bold} best, \underline{underline} second-best unrounded mean,
ties share rank). Copies and Exact (oracle-partition seeds of 3) list
ST1/AV1/AV2. Mem.\ is ST1 retained payload (replay counts stored slots;
HBC-adapted affinity includes 256 routing samples/task). Fixed-threshold
OccRoute uses flattened transitions (identical routes to episode weighting at
$\tau{=}0.15$ across all nine runs); TSN-Core omits affinity routing.}
\label{tab:main_results}
\begin{tabular}{l|ccc|ccc}
\toprule
\textbf{Method} & \textbf{SimpleTown Topo-1} & \textbf{AmazeVille Topo-1} & \textbf{AmazeVille Topo-2} & \textbf{Copies} & \textbf{Exact} & \textbf{Mem.\ (MiB)} \\
\midrule
OccRoute (ours) & $\underline{0.978} \pm 0.004$ & $\underline{0.861} \pm 0.021$ & $0.899 \pm 0.018$ & 5/4/4 & 3/3;3/3;3/3 & 17.3 \\
Fixed-threshold OccRoute & $\underline{0.978} \pm 0.004$ & $0.859 \pm 0.012$ & $0.819 \pm 0.048$ & 5/3/2 & -- & 17.3 \\
PNN & $\mathbf{0.988} \pm 0.003$ & $\mathbf{0.885} \pm 0.018$ & $\mathbf{0.927} \pm 0.018$ & 8/8/8 & -- & 40.1 \\
HiSPO & $0.975 \pm 0.005$ & $0.799 \pm 0.006$ & $0.833 \pm 0.042$ & 1/1/1 & -- & 6.8 \\
Replay (full) & $0.947 \pm 0.009$ & $0.593 \pm 0.035$ & $0.878 \pm 0.040$ & 1/1/1 & -- & 53.5 \\
Replay (buf-128) & $0.936 \pm 0.005$ & $0.601 \pm 0.034$ & $\underline{0.905} \pm 0.031$ & 1/1/1 & -- & 28.1 \\
TSN-Affinity (action, HBC) & $0.973 \pm 0.005$ & $0.844 \pm 0.023$ & $0.875 \pm 0.025$ & 8/4.3/4.3 & 0/3;1/3;2/3 & 27.2 \\
TSN-Affinity (latent, HBC) & $0.968 \pm 0.008$ & $0.847 \pm 0.002$ & $0.847 \pm 0.071$ & 2.7/2.7/3.3 & 0/3;0/3;2/3 & 12.2 \\
TSN-Core & $0.849 \pm 0.065$ & $0.577 \pm 0.083$ & $0.571 \pm 0.057$ & 1/1/1 & -- & 7.3 \\
Finetune & $0.946 \pm 0.005$ & $0.432 \pm 0.030$ & $0.752 \pm 0.042$ & 1/1/1 & -- & 1.3 \\
Scratch-$N$ & $\underline{0.978} \pm 0.008$ & $0.840 \pm 0.026$ & $0.860 \pm 0.006$ & 8/8/8 & -- & 10.5 \\
\bottomrule
\end{tabular}
\end{table*}

%% file: figures/tables/tab_signal_ablation.tex
% AUTO-GENERATED fixed-operating-point diagnosis.
\begin{table*}[t]
\centering
\renewcommand{\arraystretch}{0.98}
\setlength{\aboverulesep}{0pt}
\setlength{\belowrulesep}{0pt}
\small
\caption{Fixed-threshold signal ablation at shared $\tau{=}0.15$
(mean$\pm$sample SD, 3 seeds). Action and latent use
moment-based signatures (not self-normalized OccRoute or HBC-adapted affinity)
and both collapse to one copy on both streams.}
\label{tab:signal_ablation}
\begin{tabular}{l|cc|cc}
\toprule
\textbf{Routing signal} & \textbf{AmazeVille Topo-1} & \textbf{AV copies} & \textbf{SimpleTown Topo-1} & \textbf{ST copies} \\
\midrule
Fixed-threshold occupancy & $\underline{0.859} \pm 0.012$ & 3 & $\underline{0.978} \pm 0.004$ & 5 \\
Action (moments) & $0.577 \pm 0.083$ & 1 & $0.848 \pm 0.065$ & 1 \\
Latent (moments) & $0.577 \pm 0.083$ & 1 & $0.849 \pm 0.065$ & 1 \\
Random & $0.835 \pm 0.010$ & 8 & $\mathbf{0.979} \pm 0.008$ & 8 \\
Oracle (maze-ID) & $\mathbf{0.861} \pm 0.021$ & 4 & $\underline{0.978} \pm 0.004$ & 5 \\
\bottomrule
\end{tabular}
\end{table*}

%% file: figures/tables/tab_equal_budget_signal.tex
% AUTO-GENERATED occurrence-disjoint end-to-end comparison across all three streams.
\begin{table*}[t]
\centering
\renewcommand{\arraystretch}{0.95}
\setlength{\aboverulesep}{0pt}
\setlength{\belowrulesep}{0pt}
\small
\setlength{\tabcolsep}{4.5pt}
\caption{Occurrence-disjoint evaluation at $K{=}25$ across all three streams
(mean$\pm$sample SD, 3 seeds). Top: shared self-normalized rule ($\gamma{=}2$) vs.\
moment descriptors on ST1/AV1. Bottom: episode-weighted AV2 comparisons with
LOSO thresholds ($\gamma{=}1.17$, $\tau{=}0.086$ from ST1/AV1) and matched-copy
controls pinned to LOSO OccRoute (4/2/3 copies, full 8-arm and per-seed tables
in Appendix~A.9).}
\label{tab:equal_budget_signal}
\begin{tabular}{l|l|cccc}
\toprule
\textbf{Stream} & \textbf{Variant / Signal} & \textbf{Final} & \textbf{F1} & \textbf{Exact} & \textbf{Copies} \\
\midrule
SimpleTown Topo-1 & Occupancy (self-norm, $\gamma{=}2$) & $\underline{0.812} \pm 0.043$ & $\mathbf{0.273} \pm 0.040$ & 0/3 & $1.3 \pm 0.6$ \\
SimpleTown Topo-1 & Action moments (self-norm, $\gamma{=}2$) & $0.784 \pm 0.016$ & $0.250 \pm 0.000$ & 0/3 & $1.0 \pm 0.0$ \\
SimpleTown Topo-1 & Latent moments (self-norm, $\gamma{=}2$) & $\mathbf{0.843} \pm 0.095$ & $\underline{0.267} \pm 0.029$ & 0/3 & $1.3 \pm 0.6$ \\
\midrule
AmazeVille Topo-1 & Occupancy (self-norm, $\gamma{=}2$) & $\mathbf{0.761} \pm 0.048$ & $\mathbf{0.917} \pm 0.072$ & 1/3 & $3.3 \pm 0.6$ \\
AmazeVille Topo-1 & Action moments (self-norm, $\gamma{=}2$) & $\underline{0.753} \pm 0.057$ & $\underline{0.467} \pm 0.208$ & 0/3 & $2.0 \pm 0.0$ \\
AmazeVille Topo-1 & Latent moments (self-norm, $\gamma{=}2$) & $0.592 \pm 0.117$ & $0.424 \pm 0.239$ & 0/3 & $2.0 \pm 0.0$ \\
\midrule
AmazeVille Topo-2 & Occupancy (self-norm, LOSO $\gamma{=}1.17$) & $\underline{0.800} \pm 0.036$ & $\underline{0.594} \pm 0.035$ & 0/3 & $3.0 \pm 1.0$ \\
AmazeVille Topo-2 & Occupancy (self-norm, default $\gamma{=}2$) & $0.741 \pm 0.110$ & $0.471 \pm 0.146$ & 0/3 & $1.7 \pm 0.6$ \\
AmazeVille Topo-2 & Occupancy (fixed, LOSO $\tau{=}0.086$) & $0.788 \pm 0.029$ & $0.413 \pm 0.137$ & 0/3 & $6.7 \pm 0.6$ \\
AmazeVille Topo-2 & Occupancy (fixed, default $\tau{=}0.15$) & $\mathbf{0.807} \pm 0.029$ & $\mathbf{0.663} \pm 0.202$ & 0/3 & $4.3 \pm 0.6$ \\
AmazeVille Topo-2 & Random (matched copies) & $0.748 \pm 0.119$ & $0.421 \pm 0.202$ & 0/3 & $3.0 \pm 1.0$ \\
AmazeVille Topo-2 & Action affinity (HBC, matched copies) & $0.736 \pm 0.062$ & $0.186 \pm 0.017$ & 0/3 & $3.0 \pm 1.0$ \\
\bottomrule
\end{tabular}
\end{table*}

%% file: sections/6_analysis.tex
\section{Analysis and Discussion}
\label{sec:analysis}

\paragraph{Allocation diversity and recurrence solve different problems.}
Aggregate success often hides two distinct effects. Recurrence-blind allocation prevents destructive overwrite simply by isolating tasks into fresh copies, whereas OccRoute identifies when an incoming batch should reuse an existing copy. At matched final capacity on occurrence-disjoint data, recurrence-aware routing outperforms capacity-limited behavioral routing across seeds and raises mean success over random allocation. Calibrated controls further show that per-signal thresholds can recover identity information hidden by a shared absolute operating point.

\begin{figure}[tp]
    \centering
    \includegraphics[width=0.70\columnwidth]{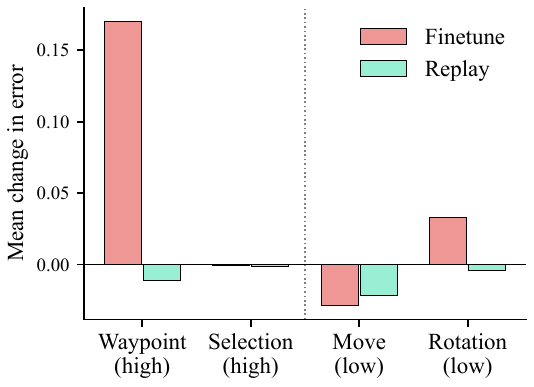}
    \caption{Per-module mean error change on SimpleTown Topo-1 across the seven later-exposed task positions (positive values mark degradation relative to task-diagonal error, Appendix~A.6).}
    \label{fig:interference}
\end{figure}

\paragraph{Interference concentrates in waypoint prediction.}
Figure~\ref{fig:interference} localizes where sequential forgetting occurs inside the hierarchical policy. Across Finetune updates, error growth concentrates in high-level waypoint prediction rather than low-level motor controls, which transfer more readily across corridors (aggregation and truncation checks in Appendix~A.6). The hierarchical routing ablation under Fixed-threshold OccRoute aligns with this structure: routing only the high level avoids the low-level-only collapse, while routing both levels yields the highest success. Protecting masked high-level weights while keeping the low level adaptable within each routed copy directly reflects this asymmetry.

\paragraph{Scope and limitations.}
OccRoute detects recurrence from observed spatial occupancy, requiring shared-frame positions, known boundaries, and adequate batch coverage. Order, support-shift, and coordinate stress tests quantify these boundaries in Appendix~A.11. Reusing copies still leaves $O(N)$ per-occurrence mask growth even after bit-packing, motivating mask consolidation. The main experiments cover two navigation families (SimpleTown and AmazeVille). An exploratory six-stage Meta-World \citep{yu2020metaworld} pilot (Appendix~A.12) tests end-effector occupancy outside navigation. The descriptor retains task-identity information (AUROC $0.843$), and a two-copy allocation reduces policy tensor payload by $53\%$ relative to six-copy always-new allocation. Default gating nevertheless over-merges Reach with Pick-Place and lowers final-step success by $5$ percentage points, defining the current scope of cross-domain reuse.

%% file: sections/7_conclusion.tex
\section{Conclusion}

We separate two decisions frequently conflated in continual offline reinforcement learning: protecting tasks via copy diversity and recognizing when a protected copy should be reused. OccRoute addresses reuse with a parameter-free spatial occupancy descriptor normalized by task-internal subsampling variation, retaining no trajectories and negligible router state. On standard full-batch streams, OccRoute recovers all nine oracle partitions and outperforms adapted behavioral affinity criteria on partition recovery. Occurrence-disjoint and matched-copy controls isolate recurrence-aware routing gains under capacity constraints, while 25-task accounting separates copy reuse from mask growth, clarifying the conditions for scalable reuse. Future work can combine support-robust descriptors with mask consolidation, preserving the simplicity of boundary-level reuse while extending it to longer streams and less structured observation spaces. This direction retains the practical benefits of compact routing while addressing the limitations identified by the controls.

%% file: sections/A_appendix.tex
\section{Appendix}

This technical appendix collects implementation specifications, protocol summaries, and complete experimental tables supporting the main paper. Section~\ref{app:implementation} and Section~\ref{app:streams} document the shared architecture, protocol matrix, stream provenance, standard-stream input audit, HBC-adapted affinity comparators, and forward-transfer checks. Sections~\ref{app:calibrated_screen}--\ref{app:robustness_stress} provide calibrated controls, three-stream disjoint and held-out diagnostics, coverage subsampling, hierarchical ablations, complete decoupled AmazeVille Topo-2 tables, capacity accounting with lossless mask bit-packing, 25-task long-stream runs, and robustness audits. Section~\ref{app:metaworld} reports the exploratory Meta-World cross-domain feasibility pilot, and Section~\ref{app:code} lists reproducibility details.

\subsection{Implementation, Protocol Matrix, and Descriptor Definitions}
\label{app:implementation}

All multi-seed navigation runs use training seeds $100$, $200$, and $300$. Each task is trained for $100{,}000$ updates with mini-batches of $64$. Both hierarchy levels use a residual multilayer perceptron with input dimension $142$, two hidden layers of width $256$, GELU activations, layer normalization, dropout $0.1$, and variance-scaling initialization with factor $0.1$. The high-level network outputs seven coordinates (mean and log standard deviation of a three-dimensional relative waypoint plus one waypoint-selection logit), and the low-level network outputs $16$ coordinates parameterizing eight action dimensions. The waypoint horizon is five steps on SimpleTown and ten on AmazeVille.

The behavior-cloning objective sums the two hierarchy losses: Bernoulli plus diagonal-Gaussian negative log likelihood (NLL) for the high level, and Bernoulli NLL (four directional controls, run, jump) plus diagonal-Gaussian NLL (sine and cosine of rotation) for the low level. Routing configurations use stored observation, position, and goal channels without feature-wise input standardization, and compute normalized direction vectors as geometric features. Adam uses $\beta_1{=}0.9$, $\beta_2{=}0.999$, $\epsilon{=}10^{-8}$, zero weight decay, learning rate $3\times10^{-4}$, cosine annealing over $100{,}000$ updates, and gradient-norm clipping at $1$. Deterministic evaluation disables dropout and uses distribution means or rounded Bernoulli probabilities.

Let $S_{t,j}$ denote success on task $j$ evaluated after completing task $t$ over $100$ deterministic episodes of at most $300$ steps each, where success requires goal contact. For $N$ tasks, final-average success is $N^{-1}\sum_{j=1}^{N}S_{N,j}$ and forgetting is $N^{-1}\sum_{j=1}^{N}(\max_{t\in\{j,\ldots,N\}}S_{t,j}-S_{N,j})$. Reported uncertainty over three seeds is the sample standard deviation. For module-level interference, a fixed evaluation batch gives error $E_{t,j}$ for task $j$ after update $t$, and the main change statistic averages $E_{N,j}-E_{j,j}$ over $j=1,\ldots,N-1$ (truncation sensitivity in Table~\ref{tab:interference_sensitivity}).

Continual capacity is managed by protected high-level masks selecting the largest absolute learned scores among unoccupied weights and biases (keep ratio $0.25$, straight-through estimator). Occupied positions receive zero subsequent gradient, and non-maskable high-level parameters (chiefly layer-normalization scales and biases) are frozen after the first task. The low-level network routes to the same copy identity but remains unmasked within that copy. OccRoute uses $G{=}12$, $B{=}32$ half-episode subsets sampled without replacement, radius quantile $0.95$ (NumPy linear interpolation), default $\gamma{=}2$, and floor $\epsilon{=}10^{-12}$. Subsampling randomness is seeded by a hash of the training seed, task index, environment string, routing signal, and a fixed subsampling tag. The environment string only determines which episodes enter the random subsets and is not otherwise used as a routing feature.

\paragraph{Aggregation parity and comparator descriptors.}
The deployed OccRoute center averages episode-normalized $12\times12$ histograms so episodes carry equal weight, with grid axes and bounds fixed from task 1. Because episode lengths vary within task batches, the Fixed-threshold OccRoute control in Main Table~2 instead normalizes a single histogram over flattened transitions. At $\tau{=}0.15$, both aggregations produce identical copy assignments on all nine standard runs. All decoupled AmazeVille Topo-2 comparisons in Main Table~4 and Section~\ref{app:equal_budget} use identical episode-weighted histograms across every occupancy arm.

Fixed-threshold diagnostic controls (Main Table~3) flatten transitions into a $16$-dimensional action-moment vector (means and standard deviations of six controls plus sine and cosine of rotation) and a $254$-dimensional raw-observation-moment vector across $127$ frame coordinates, without z-scoring, under $\tau{=}0.15$. Distinct from these moment diagnostics, the HBC-adapted TSN-Affinity comparators in Main Table~2 and Table~\ref{tab:standard_affinity} implement the two published affinity criteria on our HBC backbone: source-policy action NLL (evaluating deterministic high-level waypoints and low-level action NLL of each candidate source copy on the incoming batch) and encoder-latent diagonal-Gaussian symmetric KL (computed on the first learned hidden layer of the high-level network), retaining $256$ routing samples per task. Both thresholds ($-1.671$ and $9.926$) are selected on SimpleTown Topo-1 and AmazeVille Topo-1 development data (seeds 100 and 200) without accessing AmazeVille Topo-2.

The offline signal-separability plot (Main Figure~2) uses five SimpleTown mazes (seed $0$, $50/50$ episode split, $60$ query batches per maze and $K$, Euclidean one-nearest-neighbor classification, and global standardization across all five mazes). Its $14$-dimensional action vector combines six motion means with an eight-bin rotation histogram, and its $254$-dimensional latent vector contains raw-observation moments rather than encoder hidden states. These diagnostic vectors differ from the deployed $16$-dimensional action moments and the HBC encoder-latent criterion. The plot is a single-run transductive diagnostic without uncertainty bands. Table~\ref{tab:hyperparameters} consolidates architectural parameters, and Table~\ref{tab:protocol_matrix} summarizes the principal evaluation protocols across the paper.

Experiments ran on a Linux workstation (AMD Ryzen 9 7850X 16-core CPU, $93$\,GiB RAM, NVIDIA RTX 4070 Ti SUPER 16\,GiB GPU) using Python $3.10$, PyTorch $2.11.0$, NumPy $1.26.3$, Hydra $1.3.2$, and Gymnasium $0.29.1$, with Linux Godot executables following the Continual NavBench setup.

\input{figures/tables/tab_hyperparameters.tex}
\input{figures/tables/tab_protocol_matrix.tex}

\subsection{Task Streams, Standard-Protocol Audit, Adapted Affinity, and Forward Transfer}
\label{app:streams}

The three eight-task streams follow the public Continual NavBench codebase (\texttt{commit 5930ba5}, \texttt{simpletown.py} and \texttt{amazeville.py}), which extends the four-task streams described in the published Continual NavBench appendix (extending unique mazes from 3 to 5 on ST Topo-1, 2 to 4 on AV Topo-1, and 3 to 4 on AV Topo-2). Oracle copy identities are assigned by first occurrence solely for scoring. SimpleTown mazes share grid-aligned corridors with altered door connectivity, whereas AmazeVille mazes introduce irregular multi-level layouts with wider spatial trajectories and stronger overlap in local motion statistics.

Table~\ref{tab:standard_partition} confirms exact partition recovery by OccRoute across all nine standard runs. Across these runs, all $48$ same-maze return pairs contain identical complete episode sets in identical orders. Consequently, simple duplicate-set detection and episode-weighted fixed $\tau{=}0.05$ also achieve $9/9$ exact recovery, motivating the occurrence-disjoint protocol used below.

Table~\ref{tab:standard_affinity} reports complete metrics for the $18$-run standard-protocol HBC-adapted TSN-Affinity comparators. Both criteria achieve strong final success yet recover fewer exact partitions than OccRoute ($3/9$ for action-loss and $2/9$ for latent-KL, with $2/3$ each on AV Topo-2 and $0/3$ on ST Topo-1). On ST Topo-1, adapted action-loss achieves $0.973$ final success by allocating eight copies ($0.000$ F1), reinforcing that success alone does not reflect recurrence recovery. On AV Topo-2, latent-KL seed $300$ over-merges into two copies ($0.765$ final success), driving its higher variance ($0.071$ SD).

\begin{figure*}[t]
    \begin{center}
    \subfloat[SimpleTown maze 0]{\includegraphics[width=0.19\textwidth]{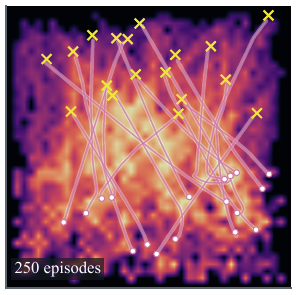}}
    \hfill
    \subfloat[SimpleTown maze 2]{\includegraphics[width=0.19\textwidth]{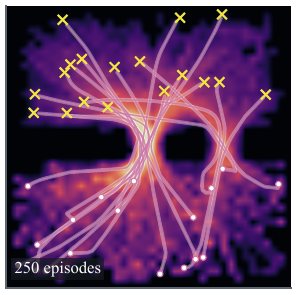}}
    \hfill
    \subfloat[SimpleTown maze 3]{\includegraphics[width=0.19\textwidth]{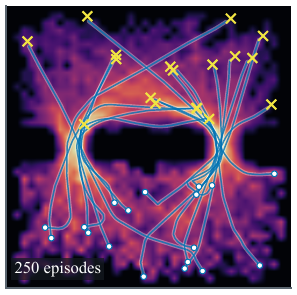}}
    \hfill
    \subfloat[SimpleTown maze 4]{\includegraphics[width=0.19\textwidth]{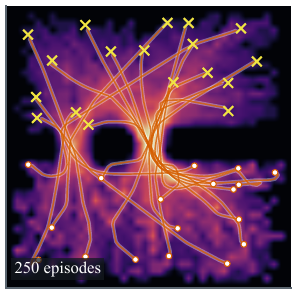}}
    \hfill
    \subfloat[SimpleTown maze 7]{\includegraphics[width=0.19\textwidth]{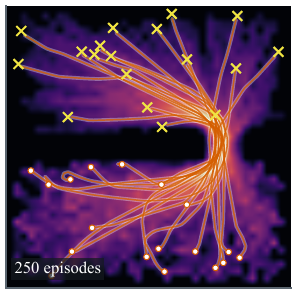}}
    \end{center}
    \caption{Demonstration coverage reconstructed from stored episode positions in SimpleTown mazes. Curves show representative demonstrations, circles mark starts, crosses mark goals, and shading shows visited density.}
    \label{fig:environment_coverage_simpletown}
\end{figure*}

\begin{figure*}[t]
    \begin{center}
    \subfloat[AmazeVille maze 1 high]{\includegraphics[width=0.2\textwidth]{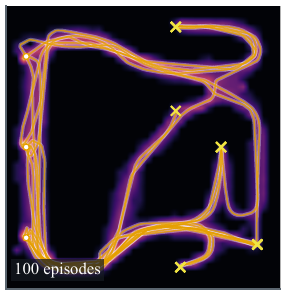}} \hfill
    \subfloat[AmazeVille maze 2 high]{\includegraphics[width=0.2\textwidth]{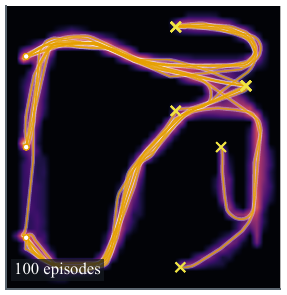}} \hfill
    \subfloat[AmazeVille maze 3 high]{\includegraphics[width=0.2\textwidth]{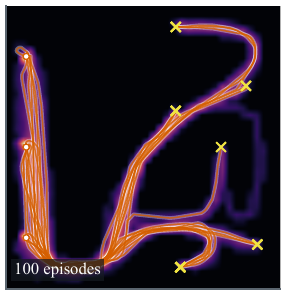}} \hfill
    \subfloat[AmazeVille maze 4 high]{\includegraphics[width=0.2\textwidth]{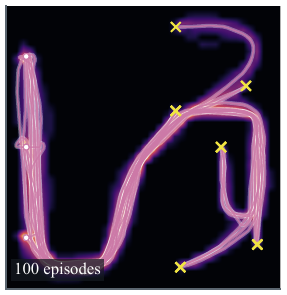}} \hfill
    \end{center}
    \caption{Demonstration coverage reconstructed from stored episode positions in AmazeVille mazes.}
    \label{fig:environment_coverage_amazeville}
\end{figure*}

Table~\ref{tab:fwt_summary} reports paired forward-transfer metrics relative to standard Scratch-1 on SimpleTown Topo-1 and AmazeVille Topo-1, separating post-training diagonal benchmark FWT ($S_{t,t}-S^{\text{scratch1}}_{t,t}$) from pre-training next-task gain ($S_{t,t+1}-S^{\text{scratch1}}_{t,t+1}$, evaluated under the most recently active route before seeing task $t+1$). AmazeVille Topo-1 shows modest positive transfer ($+1.08$\,pp diagonal FWT and $+1.14$\,pp next-task gain), while SimpleTown Topo-1 is near zero ($+0.17$\,pp and $-0.67$\,pp). Comparable standard Scratch-1 matrices are unavailable for AmazeVille Topo-2. Figures~\ref{fig:environment_coverage_simpletown} and~\ref{fig:environment_coverage_amazeville} visualize demonstration coverage reconstructed from stored position trajectories.

\input{figures/tables/tab_standard_partition.tex}
\input{figures/tables/tab_standard_affinity.tex}
\input{figures/tables/tab_fwt_summary.tex}

\subsection{Calibrated Signal Control}
\label{app:calibrated_screen}

Because occupancy, action-moment, and latent-moment descriptors live on different distance scales, Main Table~3 cannot by itself tell whether behavioral moments lack maze identity. Here each signal receives a labeled threshold fitted on held-out calibration pairs together with an oracle copy cap on seed $100$. Table~\ref{tab:calibrated_screen} shows that once calibrated per signal and capped to the oracle copy count, all three descriptors recover the exact oracle route and identical final success on both SimpleTown Topo-1 and AmazeVille Topo-1. This mechanistic check separates information content from label-free operating-point transfer.

\input{figures/tables/tab_calibrated_decision_screen.tex}

\subsection{Disjoint-Coverage Routing Across All Three Streams}
\label{app:disjoint_coverage}

\begin{figure*}[t]
    \begin{center}
    \subfloat[Occurrence 1 (T2).]{\includegraphics[width=0.22\textwidth]{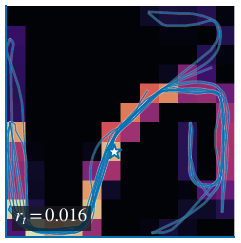}} \hfill
    \subfloat[Occurrence 2 (T3).]{\includegraphics[width=0.22\textwidth]{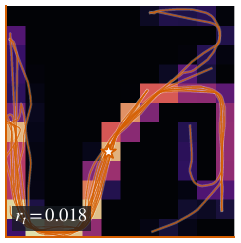}} \hfill
    \subfloat[Occurrence 3 (T5).]{\includegraphics[width=0.22\textwidth]{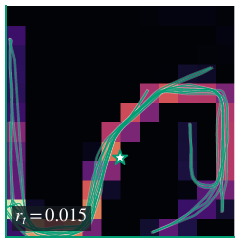}} \hfill
    \subfloat[Occurrence 4 (T7).]{\includegraphics[width=0.22\textwidth]{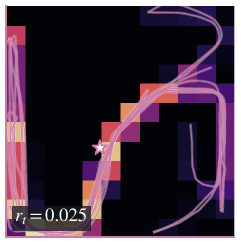}}

    \medskip
    \subfloat[Cross-task distance, within-task scale, and normalized score. Green points reuse the stored maze-4 prototype; orange points create a new copy.]{\includegraphics[width=0.50\textwidth]{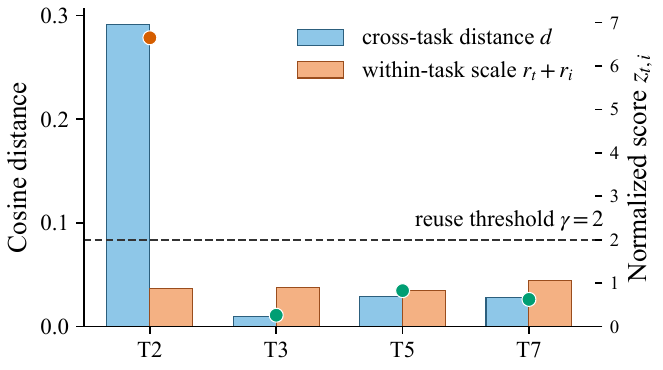}} \hfill
    \subfloat[Task stream and recovered copy assignment.]{\includegraphics[width=0.50\textwidth]{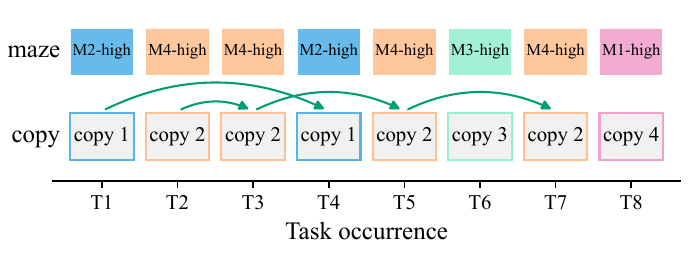}}
    \end{center}
    \caption{(a)--(d): Disjoint-coverage routing for repeated AmazeVille maze 4-high. The four panels use non-overlapping episode subsets, mark each occupancy center with a star, and annotate the repeated-subsampling radius $r_t$. (e): Sequential normalized scores relative to $\gamma=2$. (f): Recovered copy assignment across the eight-task stream.}
    \label{fig:recurrence_coverage}
\end{figure*}

To test recurrence recognition without shared episode identifiers, we partition the episodes of each maze into as many mutually disjoint subsets as the maze occurs in the stream, repeated over five deterministic partition seeds at $\gamma\in\{1.5,2.0\}$. Table~\ref{tab:disjoint_coverage} reports all three streams. Occupancy recovers $5/5$ exact routes on both SimpleTown Topo-1 and AmazeVille Topo-1 under both thresholds, while action and latent moments produce repeated false merges. On the harder AmazeVille Topo-2 stream, occupancy still attains higher route accuracy and fewer false merges than action and latent moments at both $\gamma{=}1.5$ ($0.800$ vs.\ $0.500$/$0.500$, $1/5$ exact) and $\gamma{=}2.0$ ($0.600$ vs.\ $0.450$/$0.475$, $0/5$ exact), motivating the leave-one-stream-out threshold study in Section~\ref{app:equal_budget}. Figure~\ref{fig:recurrence_coverage} illustrates the four disjoint occurrences of AmazeVille maze 4-high in Topo-1.

\input{figures/tables/tab_disjoint_coverage.tex}

\subsection{Held-Out Routing Diagnosis and Coverage Subsampling}
\label{app:routing_diagnosis}

We measure task-batch identity content under an isolated $50/25/25\%$ support/calibration/test split per maze, constructing prototypes and grid bounds strictly from support and scoring only on held-out test batches. Table~\ref{tab:routing_diagnosis} reports the split-seed-$0$ protocol across all three streams (including AmazeVille Topo-2, where occupancy reaches AUROC $0.938$ and margin $+0.076$, while route accuracy is $0.750$ vs.\ $0.875$ for latent moments). Table~\ref{tab:multisplit_signature} extends this threshold-free evaluation to five deterministic splits (seeds $0$--$4$): occupancy attains the highest task-batch AUROC and retrieval margin on all three streams ($0.971\pm0.024$ vs.\ $0.817\pm0.068$ and $0.842\pm0.075$ on AmazeVille Topo-2). At the single-episode level on AmazeVille Topo-2, occupancy AUROC drops to $0.703$, confirming that batch aggregation is essential for reliable discrimination.

To decouple spatial coverage from episode independence, Table~\ref{tab:av2_coverage_truncation} compares step-matched trajectory subsampling on AmazeVille Topo-2. Uniformly sampling $16$, $32$, or $64$ steps across each trajectory preserves $98.3\%$--$99.8\%$ grid-cell recall and AUROC $0.946$--$0.971$, whereas taking only the first $16$ prefix steps drops recall to $12.5\%$ and AUROC to $0.529$. Coverage loss, rather than episode disjointness alone, drives occupancy degradation.

\input{figures/tables/tab_routing_diagnosis.tex}
\input{figures/tables/tab_multisplit_signature.tex}
\input{figures/tables/tab_av2_coverage_truncation.tex}

\subsection{Hierarchical Routing}
\label{app:hierarchical}

\begin{figure}[t]
    \centering
    \includegraphics[width=0.8\columnwidth]{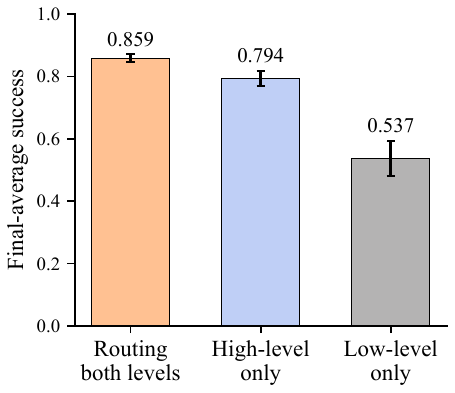}
    \caption{Hierarchical routing ablation under Fixed-threshold OccRoute on AmazeVille Topo-1 (three seeds).}
    \label{fig:hierarchical_ablation}
\end{figure}

Figure~\ref{fig:hierarchical_ablation} and Table~\ref{tab:hierarchical} assign high-level and low-level modules independently on AmazeVille Topo-1 under Fixed-threshold OccRoute. Routing both levels achieves the highest final success, routing only the high level avoids the low-level-only collapse, and the gap between high-only and both-level routing reflects useful low-level specialization within each copy. Table~\ref{tab:interference_sensitivity} confirms that waypoint prediction exhibits the largest positive degradation for Finetune across all three position-window definitions (first six, exposed seven, and all eight tasks), while Replay shows no positive mean degradation under the seven-position definition.

\input{figures/tables/tab_hierarchical_ablation.tex}
\input{figures/tables/tab_interference_sensitivity.tex}

\subsection{Fixed-Threshold Novelty Gate}
\label{app:novelty_gate}

Fixed-threshold OccRoute can optionally add a separate novelty gate forcing a new copy whenever cosine distance exceeds $0.10$ prior to the $\tau=0.15$ reuse check. Table~\ref{tab:novelty_gate} shows on AmazeVille Topo-1 that this gate expands copies from three to four and lowers measured forgetting without changing the final success band, matching the four-copy partition recovered directly by OccRoute without a second threshold.

\input{figures/tables/tab_novelty_gate.tex}

\subsection{Fixed-Threshold Sensitivity}
\label{app:sensitivity}

Offline sweeps of Fixed-threshold OccRoute diagnose why a single absolute threshold transfers poorly across streams. On SimpleTown Topo-1, routing is exact at $\tau\in\{0.05,0.10,0.15\}$, budgets $\{5,10,25,50,\text{all}\}$, and grids $\{12,16,24\}$, while $\tau\in\{0.20,0.25\}$ or grids $\{6,8\}$ cause false merges. On AmazeVille Topo-1, default $\tau=0.15$ merges one maze, whereas $\tau=0.10$, $K=25$, or $G=24$ restores exact routing. Self-normalization replaces per-stream absolute threshold tuning with a dimensionless scale comparison.

\subsection{Decoupled AV2 Controls, Budget Scaling, Capacity Accounting, and Mask Packing}
\label{app:equal_budget}

Main Table~4 summarizes occurrence-disjoint training across all three streams. Here we report the full $24$-run AmazeVille Topo-2 decoupled study ($K{=}25$, identical episode-weighted $12\times12$ occupancy histograms across every occupancy arm, and frozen LOSO thresholds $\gamma{=}1.166$ and $\tau{=}0.086$ selected on ST1/AV1 without seeing AV2). Threshold selection maximizes mean novelty balanced accuracy over the two development streams and fit seeds 100/200, with ties resolved toward the smaller threshold. Development seed 300 is used only for validation. This selection uses recurrence labels outside AV2, while target-stream routing remains label-free at deployment. Table~\ref{tab:av2_decoupled_full} lists all eight operating points including default HBC-adapted action and latent-KL affinity, forgetting, and deployed state bytes (noting that HBC-adapted affinity rows additionally retain $1.19$\,MB of routing-sample tensors). Table~\ref{tab:av2_matched_per_seed} compares complete routing rules at identical final copy counts and model bytes per seed ($4/2/3$ copies across seeds $100/200/300$): LOSO OccRoute outperforms capacity-limited HBC action affinity in every seed ($+5.25$, $+9.50$, and $+4.50$\,pp; mean $+6.42\pm2.70$\,pp) and outperforms matched-copy random allocation in two of three seeds (mean $+5.29\pm8.96$\,pp). Default fixed-threshold occupancy ($\tau{=}0.15$) achieves the highest overall mean success ($0.807$) and lower forgetting than LOSO OccRoute at $4.3$ copies, scoping the self-normalization advantage to capacity-constrained operating points.

Tables~\ref{tab:av2_loso_scaling} and~\ref{tab:nested_budget} quantify sample-size scaling on occurrence-disjoint data. The routing-only LOSO sweep reselects thresholds at each budget with the development rule above; Table~\ref{tab:av2_loso_scaling} reports the selected values alongside F1. Under LOSO tuning on AmazeVille Topo-2, self-normalized OccRoute achieves higher mean F1 than LOSO fixed-threshold routing at every tested budget and recovers $2/3$ exact partitions at $K{=}33$ (F1 $0.875$). In nested disjoint budgets under default thresholds (Table~\ref{tab:nested_budget}), SimpleTown Topo-1 transitions from $0/3$ exact at $K{=}10$ and $K{=}25$ to $3/3$ exact at $K{=}83$, and mean empirical radius $\bar{r}$ shrinks monotonically with $K$ on all three streams, confirming its sample-size dependence.

\begin{figure*}[t]
    \centering
    \subfloat[SimpleTown Topo-1. Both OccRoute variants recover the same five-copy route.]{\includegraphics[width=0.47\textwidth]{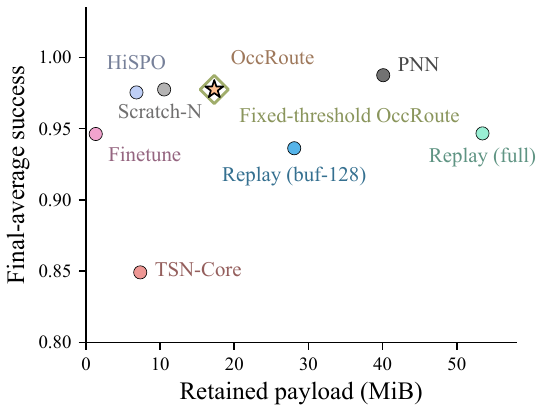}}
    \hfill
    \subfloat[AmazeVille Topo-1. Self-normalization increases routed copies from three to four.]{\includegraphics[width=0.47\textwidth]{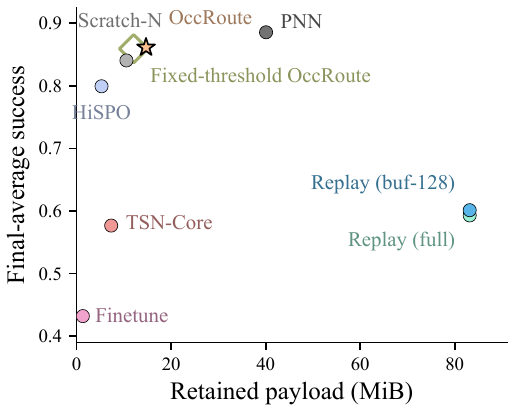}}
    \caption{Final-average success versus retained tensor payload on the two standard streams complementary to Main Figure~4.}
    \label{fig:capacity_pareto_remaining}
\end{figure*}

Table~\ref{tab:capacity} decomposes eight-task retained state into policy copies, per-occurrence masks and metadata, router prototypes, and replay buffers. Figure~\ref{fig:capacity_pareto_remaining} completes the memory-performance plots for SimpleTown Topo-1 and AmazeVille Topo-1. Table~\ref{tab:capacity_projection} projects linear mask growth to $100$ tasks when five copies remain fixed. Table~\ref{tab:mask_packing} reports lossless reconstruction of $1{,}480$ binary mask tensors, comprising $792$ per-task, $192$ consolidated, and $496$ runtime tensors. For the per-task group, bit-packing reduces payload by ${\approx}32\times$ ($5.19\to0.16$\,MiB at $8$ tasks; $16.21\to0.51$\,MiB at $25$ tasks) while leaving linear $O(N)$ growth and the runtime policy loader unchanged.

\input{figures/tables/tab_av2_decoupled_full.tex}
\input{figures/tables/tab_av2_matched_per_seed.tex}
\input{figures/tables/tab_av2_loso_scaling.tex}
\input{figures/tables/tab_nested_budget.tex}
\input{figures/tables/tab_capacity_accounting.tex}

\input{figures/tables/tab_capacity_projection.tex}
\input{figures/tables/tab_mask_packing.tex}

\subsection{Balanced 25-Task Stream}
\label{app:longstream}

The 25-task stream interleaves five SimpleTown mazes over five cycles with $K=50$ disjoint episodes per occurrence (exhausting all $250$ episodes per maze) and mask keep ratio $0.25$. Table~\ref{tab:longstream_summary} reports seed-level outcomes. In Main Figure~5b, prefix pairwise F1 is defined as $0$ prior to task $6$, where the first repeated maze produces the first positive oracle pair. Final per-task mask payload reaches $16.2$\,MiB in every seed ($0.65$\,MiB after task $1$) with remaining active allocatable ratio $0.316$. This stream serves as a growth and failure-mode study of OccRoute and does not include matched 25-task baselines.

\input{figures/tables/tab_longstream_summary.tex}

\subsection{Robustness, Sensitivity, and Runtime}
\label{app:robustness_stress}

\paragraph{Task-order and stress-test robustness.}
Table~\ref{tab:robustness_stress} summarizes clipping rates, $100$-permutation order audits, and controlled stress tests. SimpleTown Topo-1 and AmazeVille Topo-1 stay exact across all $100$ permutations, whereas AmazeVille Topo-2 is order-sensitive despite low clipping because first-task support determines the fixed grid bounds. Same-maze support shifts, matched-support distinct mazes, and coordinate transforms induce false splits or false merges as expected for a spatial-distribution descriptor.

\input{figures/tables/tab_robustness_stress.tex}

\paragraph{Self-normalized parameter sensitivity.}
Table~\ref{tab:selfnorm_sensitivity} varies one parameter at a time around the default operating point ($\gamma{=}2$, selected on the standard streams). The threshold $\gamma$ produces the widest F1 range, followed by episode budget $K$ and subset fraction, whereas grid resolution $G$ and subsampling count $B$ stabilize rapidly. Together with Table~\ref{tab:nested_budget}, these sweeps confirm that $r_t$ acts as an empirical within-task scale rather than a fixed-error confidence region.

\input{figures/tables/tab_selfnorm_sensitivity.tex}

\paragraph{Alternative routing designs and runtime.}
Table~\ref{tab:router_alternatives} evaluates running-mean, medoid, and multi-prototype updates alongside divergence comparators. Updating prototypes raises mean F1 without removing exact-partition failures, so OccRoute retains fixed first-occurrence prototypes. Kernel MMD recovers two of three streams using labeled leave-one-stream-out thresholds, while label-free permutation calibration for MMD or occupancy cosine distances is left to future work. On one CPU thread with in-memory positions (excluding disk I/O), boundary signature construction, radius estimation, and comparison take a median of $1.268$\,ms, compared with $0.497$\,ms median ($0.569$\,ms 95th percentile) per batch-one policy inference step ($515{,}358$ parameters, ${\approx}1.97$\,MiB active copy).

\input{figures/tables/tab_router_alternatives.tex}

\subsection{Exploratory Cross-Domain Feasibility Pilot on Meta-World}
\label{app:metaworld}

To test whether position-occupancy routing extends mechanically outside maze navigation, we ran an exploratory six-stage continual offline control pilot on Meta-World (Reach, Push, and Pick-Place repeated twice as $[A,B,C,A,B,C]$, $50$ disjoint $500$-step scripted-expert trajectories per occurrence). Using only the three-dimensional end-effector position (projecting onto the two highest-variance axes from occurrence $1$ on a $12\times12$ grid, $B{=}32$, $\gamma{=}2$), end-effector occupancy retains meaningful task-identity signal across three held-out collection seeds (descriptor AUROC $0.843\pm0.080$). However, default self-normalized gating merges Reach and Pick-Place in every seed (assigning $[0,1,0,0,1,0]$, pairwise F1 $0.600$, $0/3$ exact; calibrated fixed threshold achieves F1 $0.502\pm0.146$, $0/3$ exact), and first-task grid bounds clip $36.3\%$--$46.4\%$ of Push positions.

We further trained three-seed continual behavior-cloning policies ($256\times256$ MLP with sparse free-connection masks at keep ratio $0.25$, $10{,}000$ Adam updates per stage, $20$ fixed unseen test initializations per physical task) under three allocations: default two-copy OccRoute ($[0,1,0,0,1,0]$), always-new six-copy expansion, and three-copy oracle task identity. Table~\ref{tab:metaworld_pilot} summarizes all nine runs ($189$ closed-loop evaluation cells) under known occurrence masks and normalizers. After the final stage, default two-copy OccRoute attains $100.00\%$ any-time success averaged over the six occurrence masks while reducing policy tensor payload by $53.3\%$ relative to always-new ($1.10$\,MB vs.\ $2.36$\,MB). Its final-step success is $5.0$ percentage points lower ($76.11\pm2.55\%$ vs.\ $81.11\pm1.27\%$; latest-mask values $72.78\pm2.55\%$ vs.\ $80.00\pm3.33\%$). This difference is already present in task-diagonal evaluations; later-stage final-step values remain equal to their diagonal values. Because evaluation supplies known occurrence masks and default gating over-merges two distinct manipulation tasks, this pilot constitutes exploratory feasibility evidence rather than reliable cross-domain recurrence routing.

\input{figures/tables/tab_metaworld_pilot.tex}

\subsection{Code and Reproducibility}
\label{app:code}

All source code, Hydra experiment configurations, routing implementations, CPU diagnostic scripts, and table/figure regeneration scripts will be publicly released at \url{https://github.com/ChaofanSWUFE/OccRoute} under an open-source research license. The release package pins the fixed training seeds ($100$, $200$, and $300$), the upstream Continual NavBench stream definitions (\texttt{commit 5930ba5}), and the standalone scripts needed to reproduce all standard-stream, occurrence-disjoint, long-stream, robustness, and exploratory cross-domain evaluations.

%% file: figures/tables/tab_hyperparameters.tex
% AUTO-GENERATED from the formal protocol.
\begin{table}[htbp]
\centering
\renewcommand{\arraystretch}{1.06}
\setlength{\aboverulesep}{0pt}
\setlength{\belowrulesep}{0pt}
\small
\caption{Shared training, evaluation, masking, and architecture configuration
for routing variants. The final two rows give the respective self-normalized
and fixed-threshold operating points.}
\label{tab:hyperparameters}
\begin{tabular}{p{0.3\columnwidth}|p{0.54\columnwidth}}
\toprule
\textbf{Setting} & \textbf{Value} \\
\midrule
Training seeds & 100/200/300 \\
Optimization & Adam, lr=3e-04, CosineAnnealingLR, clip=1.0 \\
Updates / batch & 100{,}000 per task / 64 \\
High/low MLP & 142-[256, 256]-7/16, GELU, LayerNorm, dropout 0.1 \\
Waypoint horizon & SimpleTown 5; AmazeVille 10 \\
Evaluation & 100 deterministic episodes, at most 300 steps \\
Masking & high-level TSN masks, keep ratio 0.25; low-level unmasked \\
Occupancy & G=12, B=32, fraction=0.5, Q=0.95 \\
OccRoute routing & $\gamma=2.0$, $\epsilon=10^{-12}$ \\
Fixed thr. $\tau$ & 0.15 (cosine distance) \\
\bottomrule
\end{tabular}
\end{table}

%% file: figures/tables/tab_protocol_matrix.tex
% AUTO-GENERATED protocol comparison matrix.
\begin{table*}[htbp]
\centering
\renewcommand{\arraystretch}{1.06}
\setlength{\aboverulesep}{0pt}
\setlength{\belowrulesep}{0pt}
\small
\setlength{\tabcolsep}{3.5pt}
\caption{Summary of evaluation protocols across the main paper and technical
appendix, separating descriptor identity, operating-point calibration,
allocation diversity, data overlap, and long-horizon state scaling.}
\label{tab:protocol_matrix}
\begin{tabular}{p{0.18\textwidth}|p{0.16\textwidth}|p{0.17\textwidth}|p{0.18\textwidth}|p{0.22\textwidth}}
\toprule
\textbf{Protocol} & \textbf{Descriptor} & \textbf{Decision rule} & \textbf{Data / budget} & \textbf{Primary causal role} \\
\midrule
Standard streams (Main Table~2) & Occupancy, HBC action-loss / latent-KL & Self-norm ($\gamma{=}2$), fixed ($\tau{=}0.15$), dev-calibrated affinity & Full task sets; repeated mazes share episodes & Utility, capacity, and partition recovery under benchmark protocol \\
Fixed-threshold ablation (Main Table~3) & Occupancy, action/latent moments & Shared absolute $\tau{=}0.15$; random; oracle & Full ST1 / AV1 & Isolate allocation diversity from recurrence recognition \\
Calibrated screen (Appendix~A.3) & Occupancy, action/latent moments & Labeled per-signal threshold + oracle copy cap & Full ST1 / AV1 (seed 100) & Verify behavioral signals retain maze identity once calibrated \\
Disjoint equal-$K$ (Main Table~4 top) & Occupancy, action/latent moments & Shared self-norm ($\gamma{=}2$), no cap & $K{=}25$ disjoint episodes per occurrence (ST1, AV1) & Compare signals under one rule that is label-free at deployment and uses no episode overlap \\
AV2 decoupled \& matched-copy (Main Table~4 bottom, A.9) & Episode-weighted occupancy; HBC action/latent & Default \& LOSO ($\gamma{=}1.17$, $\tau{=}0.086$); matched copies & $K{=}25$ disjoint on AV2 (24 runs) & Compare complete routing rules at matched final capacity and isolate self-normalization from aggregation \\
AV2 budget \& coverage (Appendix~A.5, A.9) & Episode-weighted occupancy & Default and budget-specific LOSO thresholds & $K{=}4$--$33$ and coverage diagnostics on AV2 & Measure sample-size and coverage effects in routing-only diagnostics \\
Long stream (Main Fig.~5, A.10) & Occupancy & Self-norm ($\gamma{=}2$) & 25 tasks, $K{=}50$ disjoint (ST) & Separate policy-copy scaling from per-occurrence mask growth \\
Meta-World pilot (Appendix~A.12) & End-effector occupancy & Self-norm ($\gamma{=}2$), always-new, oracle & 6 stages (Reach/Push/PickPlace), $K{=}50$ disjoint & Exploratory cross-domain feasibility and failure-mode check \\
\bottomrule
\end{tabular}
\end{table*}

%% file: figures/tables/tab_standard_partition.tex
% AUTO-GENERATED standard-stream partition evidence.
\begin{table*}[t]
\centering
\renewcommand{\arraystretch}{1.05}
\setlength{\aboverulesep}{0pt}
\setlength{\belowrulesep}{0pt}
\scriptsize
\setlength{\tabcolsep}{3pt}
\caption{Standard-stream recurrence recovery over seeds 100, 200, and 300.
Routes use first-occurrence copy labels. Exact is the number of seeds whose
partition matches the oracle up to label permutation; F1, ARI, and NMI are
permutation-invariant partition metrics. M/S denotes false-merge/false-split
pairs.}
\label{tab:standard_partition}
\begin{tabular}{l|ll|rrrrr}
\toprule
\textbf{Stream} & \textbf{Oracle route} & \textbf{Predicted route} & \textbf{Exact} & \textbf{F1} & \textbf{ARI} & \textbf{NMI} & \textbf{M/S} \\
\midrule
ST Topo-1 & [0,1,0,2,3,0,4,2] & [0,1,0,2,3,0,4,2] & 3/3 & 1.000 & 1.000 & 1.000 & 0/0 \\
AV Topo-1 & [0,1,1,0,1,2,1,3] & [0,1,1,0,1,2,1,3] & 3/3 & 1.000 & 1.000 & 1.000 & 0/0 \\
AV Topo-2 & [0,0,1,2,0,3,2,3] & [0,0,1,2,0,3,2,3] & 3/3 & 1.000 & 1.000 & 1.000 & 0/0 \\
\bottomrule
\end{tabular}
\end{table*}

%% file: figures/tables/tab_standard_affinity.tex
% AUTO-GENERATED standard-protocol 18-run HBC-adapted affinity summary.
\begin{table*}[htbp]
\centering
\renewcommand{\arraystretch}{1.05}
\setlength{\aboverulesep}{0pt}
\setlength{\belowrulesep}{0pt}
\small
\setlength{\tabcolsep}{4pt}
\caption{Standard-protocol HBC-adapted TSN-Affinity criteria across all three
streams (18 full runs, seeds 100/200/300; mean$\pm$sample SD). Thresholds
($-1.671$ for source-policy action NLL, $9.926$ for latent diagonal-Gaussian
symmetric KL) are selected on ST1/AV1 development data without AV2. Copies
lists per-seed final counts (100/200/300). Mem.\ includes model, masks, and
256 stored routing samples per task.}
\label{tab:standard_affinity}
\begin{tabular}{l|l|cccccc}
\toprule
\textbf{Stream} & \textbf{Criterion} & \textbf{Final} & \textbf{Forgetting} & \textbf{Copies (100/200/300)} & \textbf{Pairwise F1} & \textbf{Exact} & \textbf{Mem.\ (MiB)} \\
\midrule
ST Topo-1 & Action-loss (HBC) & $0.973 \pm 0.005$ & $0.000 \pm 0.000$ & 8/8/8 & $0.000 \pm 0.000$ & 0/3 & 27.2 \\
ST Topo-1 & Latent-KL (HBC) & $0.968 \pm 0.008$ & $0.009 \pm 0.007$ & 3/3/2 & $0.428 \pm 0.144$ & 0/3 & 12.2 \\
AV Topo-1 & Action-loss (HBC) & $0.844 \pm 0.023$ & $0.008 \pm 0.009$ & 5/4/4 & $0.811 \pm 0.164$ & 1/3 & 16.8 \\
AV Topo-1 & Latent-KL (HBC) & $0.847 \pm 0.002$ & $0.017 \pm 0.003$ & 2/3/3 & $0.784 \pm 0.088$ & 0/3 & 12.3 \\
AV Topo-2 & Action-loss (HBC) & $0.875 \pm 0.025$ & $0.003 \pm 0.004$ & 5/4/4 & $0.917 \pm 0.144$ & 2/3 & 16.2 \\
AV Topo-2 & Latent-KL (HBC) & $0.847 \pm 0.071$ & $0.022 \pm 0.033$ & 4/4/2 & $0.852 \pm 0.257$ & 2/3 & 13.7 \\
\bottomrule
\end{tabular}
\end{table*}

%% file: figures/tables/tab_fwt_summary.tex
% AUTO-GENERATED benchmark FWT and next-task gain summary.
\begin{table*}[htbp]
\centering
\renewcommand{\arraystretch}{1.05}
\setlength{\aboverulesep}{0pt}
\setlength{\belowrulesep}{0pt}
\small
\setlength{\tabcolsep}{4pt}
\caption{Forward-transfer metrics for OccRoute relative to Scratch-1 (percentage
points, mean$\pm$sample SD over three seeds). Benchmark FWT compares
post-training diagonal entries $S_{t,t}$; next-task gain compares pre-training
entries $S_{t,t+1}$ using the most recently active route. AmazeVille Topo-2 is
omitted because comparable standard Scratch-1 matrices are unavailable.}
\label{tab:fwt_summary}
\begin{tabular}{l|ccc}
\toprule
\textbf{Stream} & \textbf{Benchmark FWT (pp)} & \textbf{Next-task gain (pp)} & \textbf{Next-task succ.\ (\%)} \\
\midrule
ST Topo-1 & $+0.17 \pm 0.38$ & $-0.67 \pm 4.02$ & $80.76 \pm 0.82$ \\
AV Topo-1 & $+1.08 \pm 1.01$ & $+1.14 \pm 0.52$ & $62.57 \pm 2.85$ \\
\bottomrule
\end{tabular}
\end{table*}

%% file: figures/tables/tab_calibrated_decision_screen.tex
% AUTO-GENERATED paired seed-100 control.
\begin{table*}[t]
\centering
\renewcommand{\arraystretch}{1.05}
\setlength{\aboverulesep}{0pt}
\setlength{\belowrulesep}{0pt}
\small
\setlength{\tabcolsep}{4pt}
\caption{Capacity-matched calibrated decision screen for paired seed 100. Each
signal uses a threshold selected on its own distance scale. Final success is a
single-seed outcome, not a multi-seed estimate.}
\label{tab:calibrated_screen}
\begin{tabular}{l|l|rrrl}
\toprule
\textbf{Stream} & \textbf{Signal} & \textbf{Threshold} & \textbf{Copies} & \textbf{Final} & \textbf{Route} \\
\midrule
SimpleTown Topo-1 & Occupancy & 0.181 & 5 & 0.973 & \texttt{[0,1,0,2,3,0,4,2]} \\
SimpleTown Topo-1 & Action & 1.52e-04 & 5 & 0.973 & \texttt{[0,1,0,2,3,0,4,2]} \\
SimpleTown Topo-1 & Latent & 4.20e-04 & 5 & 0.973 & \texttt{[0,1,0,2,3,0,4,2]} \\
AmazeVille Topo-1 & Occupancy & 0.112 & 4 & 0.840 & \texttt{[0,1,1,0,1,2,1,3]} \\
AmazeVille Topo-1 & Action & 8.28e-04 & 4 & 0.840 & \texttt{[0,1,1,0,1,2,1,3]} \\
AmazeVille Topo-1 & Latent & 1.22e-03 & 4 & 0.840 & \texttt{[0,1,1,0,1,2,1,3]} \\
\bottomrule
\end{tabular}
\end{table*}

%% file: figures/tables/tab_disjoint_coverage.tex
% AUTO-GENERATED CPU routing diagnosis across all three streams.
\begin{table*}[t]
\centering
\renewcommand{\arraystretch}{1.05}
\setlength{\aboverulesep}{0pt}
\setlength{\belowrulesep}{0pt}
\small
\setlength{\tabcolsep}{4pt}
\caption{Disjoint-coverage routing over five episode partitions across all
three streams. Occ.\ reports exact-route count (of 5), mean route accuracy,
and total false merges/splits (M/S); Act.\ and Lat.\ report mean route
accuracy and total M/S for moment-based signatures. ST/AV denote
SimpleTown/AmazeVille.}
\label{tab:disjoint_coverage}
\begin{tabular}{l|l|ccccccc}
\toprule
\textbf{$\gamma$} & \textbf{Stream} & \textbf{Occ.\ exact} & \textbf{Occ.\ acc.} & \textbf{Occ.\ M/S} & \textbf{Act.\ acc.} & \textbf{Act.\ M/S} & \textbf{Lat.\ acc.} & \textbf{Lat.\ M/S} \\
\midrule
1.5 & ST Topo-1 & 5/5 & 1.000 & 0/0 & 0.550 & 17/1 & 0.600 & 15/1 \\
1.5 & AV Topo-1 & 5/5 & 1.000 & 0/0 & 0.750 & 8/0 & 0.800 & 7/0 \\
1.5 & AV Topo-2 & 1/5 & 0.800 & 6/0 & 0.500 & 20/0 & 0.500 & 20/0 \\
2.0 & ST Topo-1 & 5/5 & 1.000 & 0/0 & 0.500 & 19/0 & 0.625 & 15/0 \\
2.0 & AV Topo-1 & 5/5 & 1.000 & 0/0 & 0.750 & 8/0 & 0.800 & 7/0 \\
2.0 & AV Topo-2 & 0/5 & 0.600 & 15/0 & 0.450 & 22/0 & 0.475 & 21/0 \\
\bottomrule
\end{tabular}
\end{table*}

%% file: figures/tables/tab_routing_diagnosis.tex
% AUTO-GENERATED held-out diagnosis across all three streams.
\begin{table*}[htbp]
\centering
\renewcommand{\arraystretch}{1.05}
\setlength{\aboverulesep}{0pt}
\setlength{\belowrulesep}{0pt}
\small
\caption{Held-out task-batch routing diagnosis across all three streams
(support/calibration/test $50/25/25\%$, split seed 0). AUROC/AUPRC score
same-maze pairs; Retr.\ is nearest support-prototype accuracy; Margin is
wrong-minus-correct distance; Novelty F1 treats a new maze as positive; Route
acc.\ also requires the reused prototype to have the correct maze identity.
Metrics use the test split only.}
\label{tab:routing_diagnosis}
\begin{tabular}{l|l|rrrrrr}
\toprule
\textbf{Stream} & \textbf{Signal} & \textbf{AUROC} & \textbf{AUPRC} & \textbf{Retr.} & \textbf{Margin} & \textbf{Novelty F1} & \textbf{Route acc.} \\
\midrule
SimpleTown Topo-1 & \textbf{Occupancy} & 1.000 & 1.000 & 1.000 & 0.177 & 1.000 & 1.000 \\
SimpleTown Topo-1 & Action & 0.710 & 0.422 & 0.400 & 0.000 & 0.833 & 0.625 \\
SimpleTown Topo-1 & Latent & 0.800 & 0.474 & 0.600 & 0.002 & 0.769 & 0.625 \\
AmazeVille Topo-1 & \textbf{Occupancy} & 0.938 & 0.893 & 0.750 & 0.088 & 0.857 & 0.875 \\
AmazeVille Topo-1 & Action & 0.792 & 0.716 & 0.500 & 0.000 & 0.889 & 0.875 \\
AmazeVille Topo-1 & Latent & 0.854 & 0.761 & 0.750 & 0.001 & 0.889 & 0.875 \\
AmazeVille Topo-2 & \textbf{Occupancy} & 0.938 & 0.804 & 0.750 & 0.076 & 0.889 & 0.750 \\
AmazeVille Topo-2 & Action & 0.750 & 0.812 & 0.750 & -0.001 & 0.857 & 0.750 \\
AmazeVille Topo-2 & Latent & 0.750 & 0.812 & 0.750 & 0.000 & 0.889 & 0.875 \\
\bottomrule
\end{tabular}
\end{table*}

%% file: figures/tables/tab_multisplit_signature.tex
% AUTO-GENERATED 5-split threshold-free task-batch signature diagnostics.
\begin{table*}[htbp]
\centering
\renewcommand{\arraystretch}{1.05}
\setlength{\aboverulesep}{0pt}
\setlength{\belowrulesep}{0pt}
\small
\setlength{\tabcolsep}{4.5pt}
\caption{Threshold-free task-batch identity diagnostics over five deterministic
$50/25/25\%$ splits (seeds 0--4; mean$\pm$sample SD). Occupancy attains the
highest AUROC and retrieval margin on all three streams.}
\label{tab:multisplit_signature}
\begin{tabular}{l|l|ccc}
\toprule
\textbf{Stream} & \textbf{Descriptor} & \textbf{AUROC} & \textbf{Retrieval margin} & \textbf{Nearest-prototype acc.} \\
\midrule
ST Topo-1 & \textbf{Occupancy} & $1.000 \pm 0.000$ & $+0.1717 \pm 0.0067$ & $1.000 \pm 0.000$ \\
ST Topo-1 & Action (moments) & $0.814 \pm 0.084$ & $+0.0002 \pm 0.0007$ & $0.600 \pm 0.200$ \\
ST Topo-1 & Latent (moments) & $0.860 \pm 0.055$ & $+0.0026 \pm 0.0007$ & $0.760 \pm 0.089$ \\
AV Topo-1 & \textbf{Occupancy} & $0.988 \pm 0.028$ & $+0.1183 \pm 0.0259$ & $0.950 \pm 0.112$ \\
AV Topo-1 & Action (moments) & $0.917 \pm 0.092$ & $+0.0008 \pm 0.0006$ & $0.850 \pm 0.224$ \\
AV Topo-1 & Latent (moments) & $0.967 \pm 0.064$ & $+0.0023 \pm 0.0007$ & $0.950 \pm 0.112$ \\
AV Topo-2 & \textbf{Occupancy} & $0.971 \pm 0.024$ & $+0.0791 \pm 0.0129$ & $0.850 \pm 0.137$ \\
AV Topo-2 & Action (moments) & $0.817 \pm 0.068$ & $+0.0004 \pm 0.0008$ & $0.650 \pm 0.137$ \\
AV Topo-2 & Latent (moments) & $0.842 \pm 0.075$ & $+0.0014 \pm 0.0008$ & $0.750 \pm 0.000$ \\
\bottomrule
\end{tabular}
\end{table*}

%% file: figures/tables/tab_av2_coverage_truncation.tex
% AUTO-GENERATED step-matched coverage truncation on AV2.
\begin{table}[htbp]
\centering
\renewcommand{\arraystretch}{1.05}
\setlength{\aboverulesep}{0pt}
\setlength{\belowrulesep}{0pt}
\small
\setlength{\tabcolsep}{4pt}
\caption{Step-matched trajectory subsampling for occupancy on AmazeVille Topo-2
(five splits; cell recall reports means, AUROC reports mean$\pm$sample SD).
Uniform sampling preserves spatial coverage and AUROC even at 16 steps, whereas
prefix truncation loses both.}
\label{tab:av2_coverage_truncation}
\begin{tabular}{l|cc}
\toprule
\textbf{Per-episode sampling} & \textbf{Cell recall} & \textbf{AUROC} \\
\midrule
Prefix 16 steps & 0.125 & $0.529 \pm 0.103$ \\
Uniform 16 steps & 0.983 & $0.946 \pm 0.032$ \\
Uniform 32 steps & 0.992 & $0.967 \pm 0.024$ \\
Uniform 64 steps & 0.998 & $0.971 \pm 0.024$ \\
Full trajectory & 1.000 & $0.971 \pm 0.024$ \\
\bottomrule
\end{tabular}
\end{table}

%% file: figures/tables/tab_hierarchical_ablation.tex
% AUTO-GENERATED hierarchical mechanism suite.
\begin{table*}[htbp]
\centering
\renewcommand{\arraystretch}{1.05}
\setlength{\aboverulesep}{0pt}
\setlength{\belowrulesep}{0pt}
\caption{Hierarchical routing ablation under Fixed-threshold OccRoute
on AmazeVille Topo-1 (mean$\pm$sample SD over three seeds).}
\label{tab:hierarchical}
\begin{tabular}{l|ccr}
\toprule
\textbf{Variant} & \textbf{Final} & \textbf{Forget} & \textbf{Copies} \\
\midrule
\textbf{Routing both levels} & $0.859 \pm 0.012$ & $0.007 \pm 0.006$ & 3 \\
High-level only & $0.794 \pm 0.024$ & $0.034 \pm 0.028$ & 3 \\
Low-level only & $0.537 \pm 0.055$ & $0.005 \pm 0.004$ & 3 \\
\bottomrule
\end{tabular}
\end{table*}

%% file: figures/tables/tab_interference_sensitivity.tex
% AUTO-GENERATED interference aggregation sensitivity.
\begin{table}[htbp]
\centering
\renewcommand{\arraystretch}{1.05}
\setlength{\aboverulesep}{0pt}
\setlength{\belowrulesep}{0pt}
\scriptsize
\setlength{\tabcolsep}{3pt}
\caption{Mean final-minus-diagonal error on SimpleTown Topo-1. Exposed 7 is
the main statistic and includes every task followed by at least one later
update. First 6 is the previous additional truncation; All 8 includes the final
task, which has no later-update exposure.}
\label{tab:interference_sensitivity}
\begin{tabular}{l|l|rrr}
\toprule
\textbf{Method} & \textbf{Metric} & \textbf{First 6} & \textbf{Exposed 7} & \textbf{All 8} \\
\midrule
Finetune & Waypoint L1 & +0.158 & +0.170 & +0.149 \\
Finetune & Selection error & +0.000 & -0.001 & +0.000 \\
Finetune & Move error & -0.036 & -0.028 & -0.025 \\
Finetune & Rotation error & +0.033 & +0.033 & +0.029 \\
Replay & Waypoint L1 & -0.012 & -0.011 & -0.010 \\
Replay & Selection error & -0.001 & -0.001 & -0.001 \\
Replay & Move error & -0.024 & -0.022 & -0.019 \\
Replay & Rotation error & -0.004 & -0.004 & -0.003 \\
\bottomrule
\end{tabular}
\end{table}

%% file: figures/tables/tab_novelty_gate.tex
% AUTO-GENERATED fixed-threshold novelty-gate control.
\begin{table}[htbp]
\centering
\renewcommand{\arraystretch}{1.05}
\setlength{\aboverulesep}{0pt}
\setlength{\belowrulesep}{0pt}
\scriptsize
\setlength{\tabcolsep}{2.5pt}
\caption{Absolute novelty gate under Fixed-threshold OccRoute on
AmazeVille Topo-1 (mean$\pm$sample SD over three seeds). ``No gate'' is the
absolute reuse threshold $\tau=0.15$ alone. The gate forces a new
copy when the nearest-prototype cosine distance exceeds $0.10$ before the reuse
decision. This control is not the self-normalized OccRoute rule; the gated
four-copy allocation coincides with the partition selected by the
self-normalized rule on this stream.}
\label{tab:novelty_gate}
\begin{tabular}{l|cccc}
\toprule
\textbf{Variant} & \textbf{Gate} & \textbf{Final} & \textbf{Forget} & \textbf{Copies} \\
\midrule
No gate & -- & $0.859 \pm 0.012$ & $0.007 \pm 0.006$ & 3 \\
With gate & 0.10 & $0.861 \pm 0.021$ & $0.001 \pm 0.002$ & 4 \\
\bottomrule
\end{tabular}
\end{table}

%% file: figures/tables/tab_av2_decoupled_full.tex
% AUTO-GENERATED complete 8-arm AV2 K=25 decoupled comparison.
\begin{table*}[htbp]
\centering
\renewcommand{\arraystretch}{1.05}
\setlength{\aboverulesep}{0pt}
\setlength{\belowrulesep}{0pt}
\small
\setlength{\tabcolsep}{4pt}
\caption{Complete eight-arm occurrence-disjoint evaluation on AmazeVille Topo-2
($K{=}25$, 24 full runs; mean$\pm$sample SD over seeds 100/200/300). All
occupancy variants use identical episode-weighted $12{\times}12$ histograms.
LOSO thresholds ($\gamma{=}1.166$, $\tau{=}0.086$) are selected on ST1/AV1
without AV2. Deployed state (MB, $10^6$\,B) sums model, canonical masks, and
routing metadata; HBC-adapted action/latent rows additionally retain $1.19$\,MB
of routing-sample tensors.}
\label{tab:av2_decoupled_full}
\begin{tabular}{l|cccccc}
\toprule
\textbf{Operating point} & \textbf{Final} & \textbf{Forgetting} & \textbf{Copies} & \textbf{Pairwise F1} & \textbf{Exact} & \textbf{Deployed (MB)} \\
\midrule
Self-norm OccRoute (LOSO $\gamma{=}1.17$) & $0.800 \pm 0.036$ & $0.046 \pm 0.038$ & $3.00 \pm 1.00$ & $0.594 \pm 0.035$ & 0/3 & 12.49 \\
Self-norm OccRoute (default $\gamma{=}2$) & $0.741 \pm 0.110$ & $0.065 \pm 0.028$ & $1.67 \pm 0.58$ & $0.471 \pm 0.146$ & 0/3 & 9.17 \\
Fixed OccRoute (LOSO $\tau{=}0.086$) & $0.788 \pm 0.029$ & $0.019 \pm 0.026$ & $6.67 \pm 0.58$ & $0.413 \pm 0.137$ & 0/3 & 23.05 \\
Fixed OccRoute (default $\tau{=}0.15$) & $0.807 \pm 0.029$ & $0.027 \pm 0.021$ & $4.33 \pm 0.58$ & $0.663 \pm 0.202$ & 0/3 & 16.14 \\
Random (matched copies) & $0.748 \pm 0.119$ & $0.055 \pm 0.059$ & $3.00 \pm 1.00$ & $0.421 \pm 0.202$ & 0/3 & 12.65 \\
Action affinity (HBC, matched copies) & $0.736 \pm 0.062$ & $0.061 \pm 0.009$ & $3.00 \pm 1.00$ & $0.186 \pm 0.017$ & 0/3 & 12.31 \\
Action affinity (HBC, default) & $0.789 \pm 0.015$ & $0.007 \pm 0.012$ & $7.67 \pm 0.58$ & $0.000 \pm 0.000$ & 0/3 & 26.29 \\
Latent-KL affinity (HBC, default) & $0.700 \pm 0.111$ & $0.100 \pm 0.017$ & $1.67 \pm 0.58$ & $0.471 \pm 0.146$ & 0/3 & 9.16 \\
\bottomrule
\end{tabular}
\end{table*}

%% file: figures/tables/tab_av2_matched_per_seed.tex
% AUTO-GENERATED per-seed matched-copy controls on AV2 K=25.
\begin{table*}[htbp]
\centering
\renewcommand{\arraystretch}{1.05}
\setlength{\aboverulesep}{0pt}
\setlength{\belowrulesep}{0pt}
\small
\setlength{\tabcolsep}{4pt}
\caption{Per-seed matched-copy comparison on AmazeVille Topo-2 ($K{=}25$).
All three arms have identical copy counts and model bytes per seed. $\Delta$
columns report percentage-point gains of LOSO self-normalized OccRoute over
capacity-limited HBC action affinity (positive in every seed, mean $+6.42\pm2.70$)
and matched-copy random allocation (mean $+5.29\pm8.96$). Fallbacks counts
tasks where capacity-limited action affinity was forced to reuse an existing copy.}
\label{tab:av2_matched_per_seed}
\begin{tabular}{c|cc|ccc|ccc}
\toprule
\textbf{Seed} & \textbf{Copies} & \textbf{Model (MB)} & \textbf{OccRoute} & \textbf{Random} & \textbf{Action (HBC)} & \textbf{$\Delta$ vs Act.\ (pp)} & \textbf{$\Delta$ vs Rand.\ (pp)} & \textbf{Fallbacks} \\
\midrule
100 & 4 & 8.25 & 0.805 & 0.826 & 0.752 & +5.25 & -2.13 & 3 \\
200 & 2 & 4.12 & 0.763 & 0.610 & 0.668 & +9.50 & +15.25 & 6 \\
300 & 3 & 6.18 & 0.834 & 0.806 & 0.789 & +4.50 & +2.75 & 5 \\
\bottomrule
\end{tabular}
\end{table*}

%% file: figures/tables/tab_av2_loso_scaling.tex
% AUTO-GENERATED AV2 LOSO sample-size scaling table.
\begin{table*}[htbp]
\centering
\renewcommand{\arraystretch}{1.05}
\setlength{\aboverulesep}{0pt}
\setlength{\belowrulesep}{0pt}
\small
\setlength{\tabcolsep}{3.5pt}
\caption{Occurrence-disjoint routing F1 on AmazeVille Topo-2 across episode
budgets (three seeds, routing-only). Threshold columns show the budget-specific
LOSO values selected on ST1 and AV1 without seeing AV2. The $K{=}25$ values match
the frozen end-to-end operating point. Natural full disjoint partitions all
available episodes of each maze without overlap.}
\label{tab:av2_loso_scaling}
\begin{tabular}{l|ccccccc}
\toprule
\textbf{Budget} & \textbf{Self-norm default} & \textbf{Self-norm LOSO} & \textbf{$\gamma$} & \textbf{Fixed default} & \textbf{Fixed LOSO} & $\tau$ & \textbf{Self-norm exact} \\
\midrule
$K{=}4$ & 0.303 & 0.282 & 1.166 & 0.000 & 0.111 & 0.158 & 0/3 \\
$K{=}8$ & 0.303 & 0.381 & 1.166 & 0.167 & 0.299 & 0.541 & 0/3 \\
$K{=}16$ & 0.387 & 0.504 & 1.166 & 0.419 & 0.222 & 0.086 & 0/3 \\
$K{=}25$ & 0.471 & 0.594 & 1.166 & 0.663 & 0.413 & 0.086 & 0/3 \\
$K{=}33$ & 0.439 & 0.875 & 1.166 & 0.833 & 0.527 & 0.293 & 2/3 \\
Natural full disjoint & 0.564 & 0.764 & 1.166 & 0.653 & 0.653 & 0.158 & 1/3 \\
\bottomrule
\end{tabular}
\end{table*}

%% file: figures/tables/tab_nested_budget.tex
% AUTO-GENERATED nested episode-budget routing sensitivity.
\begin{table*}[htbp]
\centering
\renewcommand{\arraystretch}{1.05}
\setlength{\aboverulesep}{0pt}
\setlength{\belowrulesep}{0pt}
\small
\setlength{\tabcolsep}{4.5pt}
\caption{Nested occurrence-disjoint episode budgets (episode-weighted
occupancy, three seeds, routing-only). Self-norm uses $\gamma{=}2$ and Fixed
uses $\tau{=}0.15$. Mean radius shrinks as $K$ increases, confirming that $r_t$
scales with sample size rather than acting as a fixed-error confidence region.}
\label{tab:nested_budget}
\begin{tabular}{l|cccccc}
\toprule
\textbf{Stream} & $K$ & \textbf{Self-norm exact} & \textbf{Self-norm F1} & \textbf{Fixed exact} & \textbf{Fixed F1} & \textbf{Mean radius $\bar{r}$} \\
\midrule
ST Topo-1 & 10 & 0/3 & 0.250 & 0/3 & 0.000 & 0.2192 \\
ST Topo-1 & 25 & 0/3 & 0.273 & 0/3 & 0.111 & 0.1429 \\
ST Topo-1 & 83 & 3/3 & 1.000 & 3/3 & 1.000 & 0.0523 \\
AV Topo-1 & 10 & 0/3 & 0.470 & 1/3 & 0.841 & 0.0885 \\
AV Topo-1 & 25 & 1/3 & 0.917 & 0/3 & 0.784 & 0.0385 \\
AV Topo-2 & 10 & 0/3 & 0.303 & 0/3 & 0.169 & 0.1659 \\
AV Topo-2 & 25 & 0/3 & 0.471 & 0/3 & 0.663 & 0.0889 \\
AV Topo-2 & 33 & 0/3 & 0.439 & 1/3 & 0.833 & 0.0680 \\
\bottomrule
\end{tabular}
\end{table*}

%% file: figures/tables/tab_capacity_accounting.tex
% AUTO-GENERATED capacity accounting.
\begin{table*}[htbp]
\centering
\renewcommand{\arraystretch}{1.04}
\setlength{\aboverulesep}{0pt}
\setlength{\belowrulesep}{0pt}
\scriptsize
\setlength{\tabcolsep}{3pt}
\caption{Retained capacity after eight tasks (MiB unless noted). L/U denotes
logical task-slot versus unique-source replay bounds. Replay (buf-128) caps each
task at 128 episodes.}
\label{tab:capacity}
\begin{tabular}{l|l|rrrrrr}
\toprule
\textbf{Method} & \textbf{Stream} & \textbf{Copies} & \textbf{Model} & \textbf{Masks+meta} & \textbf{Proto. (KiB)} & \textbf{Replay L/U} & \textbf{Total L/U} \\
\midrule
OccRoute & SimpleTown Topo-1 & 5 & 9.8 & 7.5 & 5.7 & -- & 17.3/17.3 \\
Fixed-threshold OccRoute & SimpleTown Topo-1 & 5 & 9.8 & 7.5 & 5.6 & -- & 17.3/17.3 \\
TSN-Core & SimpleTown Topo-1 & 1 & 2.0 & 5.4 & 0 & -- & 7.3/7.3 \\
PNN & SimpleTown Topo-1 & 8 & 40.1 & 0.0 & 0 & -- & 40.1/40.1 \\
Replay (full) & SimpleTown Topo-1 & 1 & 1.3 & 0.0 & 0 & 52.2/38.6 & 53.5/39.9 \\
Replay (buf-128) & SimpleTown Topo-1 & 1 & 1.3 & 0.0 & 0 & 26.8/22.3 & 28.1/23.6 \\
OccRoute & AmazeVille Topo-1 & 4 & 7.9 & 6.8 & 4.5 & -- & 14.7/14.7 \\
Fixed-threshold OccRoute & AmazeVille Topo-1 & 3 & 5.9 & 6.2 & 3.4 & -- & 12.1/12.1 \\
TSN-Core & AmazeVille Topo-1 & 1 & 2.0 & 5.4 & 0 & -- & 7.3/7.3 \\
PNN & AmazeVille Topo-1 & 8 & 40.1 & 0.0 & 0 & -- & 40.1/40.1 \\
Replay (full) & AmazeVille Topo-1 & 1 & 1.3 & 0.0 & 0 & 81.8/33.1 & 83.2/34.4 \\
Replay (buf-128) & AmazeVille Topo-1 & 1 & 1.3 & 0.0 & 0 & 81.8/33.1 & 83.2/34.4 \\
\bottomrule
\end{tabular}
\end{table*}

%% file: figures/tables/tab_capacity_projection.tex
% AUTO-GENERATED fixed-copy capacity projection.
\begin{table*}[htbp]
\centering
\renewcommand{\arraystretch}{1.05}
\setlength{\aboverulesep}{0pt}
\setlength{\belowrulesep}{0pt}
\small
\setlength{\tabcolsep}{2.5pt}
\caption{Retained-state projection with five policy copies and fixed occupancy
prototypes. Per-occurrence masks and routing metadata are extrapolated from the
measured eight-task payload; Router is reported in KiB and other columns in MiB.}
\label{tab:capacity_projection}
\begin{tabular}{r|rrrrr}
\toprule
\textbf{Occurrences} & \textbf{Policy} & \textbf{Shared mask} & \textbf{Task masks} & \textbf{Router} & \textbf{Total} \\
\midrule
8 & 9.8 & 2.3 & 5.2 & 10.9 & 17.3 \\
25 & 9.8 & 2.3 & 16.2 & 22.2 & 28.3 \\
50 & 9.8 & 2.3 & 32.4 & 38.7 & 44.6 \\
100 & 9.8 & 2.3 & 64.8 & 71.8 & 77.0 \\
\bottomrule
\end{tabular}
\end{table*}

%% file: figures/tables/tab_mask_packing.tex
% AUTO-GENERATED lossless binary mask bit-packing measurements.
\begin{table*}[htbp]
\centering
\renewcommand{\arraystretch}{1.05}
\setlength{\aboverulesep}{0pt}
\setlength{\belowrulesep}{0pt}
\small
\setlength{\tabcolsep}{4pt}
\caption{Measured lossless bit-packing of stored binary \texttt{float32}
mask tensors (exact reconstruction verified for all 1{,}480 tensors, including
792 per-task tensors). Bit-packing reduces the per-task mask payload by ${\approx}32\times$, while
linear $O(N)$ growth with task occurrences remains unchanged. Archive lists mean
total uncompressed \texttt{.npz} size including consolidated/runtime masks and metadata.}
\label{tab:mask_packing}
\begin{tabular}{l|cccc}
\toprule
\textbf{Stream} & \textbf{\texttt{float32} (MiB)} & \textbf{Bit-packed (MiB)} & \textbf{Ratio} & \textbf{Archive (MiB)} \\
\midrule
8 tasks (AV Topo-2) & 5.19 & 0.16 & 32.0$\times$ & 0.52 \\
25 tasks (ST balanced) & 16.21 & 0.51 & 32.0$\times$ & 0.94 \\
\bottomrule
\end{tabular}
\end{table*}

%% file: figures/tables/tab_longstream_summary.tex
% AUTO-GENERATED Round 1 long-stream summary.
\begin{table*}[htbp]
\centering
\renewcommand{\arraystretch}{1.05}
\setlength{\aboverulesep}{0pt}
\setlength{\belowrulesep}{0pt}
\small
\setlength{\tabcolsep}{4pt}
\caption{Balanced 25-task SimpleTown stream with five mazes repeated five times,
disjoint $K{=}50$ occurrences, and constant mask keep ratio $0.25$. Mask and
Total are final retained payloads in MiB; Remain is the allocatable mask ratio
in the final routed copy.}
\label{tab:longstream_summary}
\begin{tabular}{l|ccccccc}
\toprule
\textbf{Seed} & \textbf{Final} & \textbf{Forget} & \textbf{F1} & \textbf{Copies} & \textbf{Mask} & \textbf{Total} & \textbf{Remain} \\
\midrule
100 & 0.735 & 0.077 & 0.398 & 3 & 16.2 & 23.1 & 0.316 \\
200 & 0.954 & 0.011 & 0.807 & 5 & 16.2 & 26.9 & 0.316 \\
300 & 0.914 & 0.016 & 0.702 & 4 & 16.2 & 24.8 & 0.316 \\
Mean$\pm$SD & $0.868\pm0.117$ & $0.035\pm0.037$ & $0.636\pm0.212$ & $4.0\pm1.0$ & 16.2 & -- & -- \\
\bottomrule
\end{tabular}
\end{table*}

%% file: figures/tables/tab_robustness_stress.tex
% AUTO-GENERATED robustness and stress audit.
\begin{table*}[htbp]
\centering
\renewcommand{\arraystretch}{1.05}
\setlength{\aboverulesep}{0pt}
\setlength{\belowrulesep}{0pt}
\small
\setlength{\tabcolsep}{5pt}
\caption{Routing-only robustness audit under the first-task grid. Clip reports
mean/maximum position clipping. Order evaluates 100 deterministic permutations.
Support and coordinate rows use equal-budget constructed stress cases and are
not estimates of natural deployment frequency.}
\label{tab:robustness_stress}
\begin{tabular}{l|l|p{0.53\textwidth}}
\toprule
\textbf{Scope} & \textbf{Audit} & \textbf{Result} \\
\midrule
SimpleTown Topo-1 & Grid/order & clip 0.29/0.57\%; exact 100/100; F1 1.000 \\
AmazeVille Topo-1 & Grid/order & clip 0.72/2.05\%; exact 100/100; F1 1.000 \\
AmazeVille Topo-2 & Grid/order & clip 0.45/1.00\%; exact 0/100; F1 0.450 \\
All streams & Same-maze support shift & 46/52 false splits \\
All streams & Matched-support different mazes & 21/22 false merges \\
All streams & Coordinate transforms/noise & 57/104 false splits \\
\bottomrule
\end{tabular}
\end{table*}

%% file: figures/tables/tab_selfnorm_sensitivity.tex
% AUTO-GENERATED final-rule sensitivity summary.
\begin{table*}[htbp]
\centering
\renewcommand{\arraystretch}{1.05}
\setlength{\aboverulesep}{0pt}
\setlength{\belowrulesep}{0pt}
\small
\setlength{\tabcolsep}{5pt}
\caption{One-factor routing-only sensitivity of the final self-normalized rule
over the three standard streams. Best exact is the largest number of streams
with an exact partition at one tested value; F1 range summarizes mean pairwise
F1 across tested values.}
\label{tab:selfnorm_sensitivity}
\begin{tabular}{l|p{0.25\textwidth}|cc}
\toprule
\textbf{Parameter} & \textbf{Values} & \textbf{Best exact} & \textbf{Mean F1 range} \\
\midrule
$G$ & 6, 8, 12, 16, 24 & 2/3 & 0.652--0.795 \\
$B$ & 8, 16, 32, 64 & 2/3 & 0.795--0.795 \\
$K$ & 10, 25, all disjoint episodes & 2/3 & 0.407--0.795 \\
Subset fraction & 0.25, 0.5, 0.75 & 2/3 & 0.418--0.795 \\
Radius quantile & 0.5, 0.75, 0.9, 0.95, 0.99 & 2/3 & 0.795--0.889 \\
$\gamma$ & 0.5, 1.0, 1.5, 2.0, 2.5, 3.0 & 3/3 & 0.524--1.000 \\
\bottomrule
\end{tabular}
\end{table*}

%% file: figures/tables/tab_router_alternatives.tex
% AUTO-GENERATED routing-only alternatives.
\begin{table*}[htbp]
\centering
\renewcommand{\arraystretch}{1.05}
\setlength{\aboverulesep}{0pt}
\setlength{\belowrulesep}{0pt}
\small
\caption{Routing-only alternatives under equal-budget or standard-split audits.
Comparator thresholds use leave-one-stream-out selection. Prototype variants do
not change the trained method.}
\label{tab:router_alternatives}
\begin{tabular}{l|cc}
\toprule
\textbf{Variant} & \textbf{Exact} & \textbf{Mean F1} \\
\midrule
COSINE & 0/3 & 0.381 \\
JS & 0/3 & 0.483 \\
HELLINGER & 0/3 & 0.483 \\
MMD & 2/3 & 0.952 \\
Prototype: first & 2/3 & 0.795 \\
Prototype: running & 2/3 & 0.852 \\
Prototype: medoid & 2/3 & 0.852 \\
Prototype: multi & 2/3 & 0.852 \\
\bottomrule
\end{tabular}
\end{table*}

%% file: figures/tables/tab_metaworld_pilot.tex
% AUTO-GENERATED MetaWorld 6-stage feasibility pilot table.
\begin{table*}[htbp]
\centering
\renewcommand{\arraystretch}{1.05}
\setlength{\aboverulesep}{0pt}
\setlength{\belowrulesep}{0pt}
\small
\setlength{\tabcolsep}{4.5pt}
\caption{Exploratory six-stage continual offline control pilot on Meta-World
(Reach, Push, Pick-Place repeated twice; mean$\pm$sample SD over three training
seeds, 20 fixed test initializations per task). Success metrics average the six
occurrence masks after the final stage; any-time success denotes goal contact at
any point within an evaluation episode. End-effector occupancy attains descriptor
AUROC $0.843\pm0.080$, while default gating merges Reach and Pick-Place into one
copy ($[0,1,0,0,1,0]$). Policy tensor payload sums non-score weights, six
occurrence masks, normalizers, and routing prototypes.}
\label{tab:metaworld_pilot}
\begin{tabular}{l|cccc}
\toprule
\textbf{Allocation rule} & \textbf{Copies} & \textbf{Any-time succ.\ (\%)} & \textbf{Final-step succ.\ (\%)} & \textbf{Policy tensors (MB)} \\
\midrule
Default OccRoute ($\gamma{=}2$) & 2 & $100.00 \pm 0.00$ & $76.11 \pm 2.55$ & 1.10 (-53.3\%) \\
Always-new allocation & 6 & $99.72 \pm 0.48$ & $81.11 \pm 1.27$ & 2.36 \\
Oracle task identity & 3 & $100.00 \pm 0.00$ & $80.28 \pm 5.91$ & 1.42 (-40.1\%) \\
\bottomrule
\end{tabular}
\end{table*}